\documentclass[10pt]{article}
\PassOptionsToPackage{dvipsnames}{xcolor}
\usepackage[preprint]{tmlr}

\usepackage{amsmath,amssymb,amsfonts}
\usepackage{graphicx}
\usepackage{wrapfig}
\usepackage{textcomp}
\usepackage[dvipsnames]{xcolor}

\usepackage{booktabs}
\usepackage{tikz}
\usetikzlibrary{arrows.meta,positioning,fit,backgrounds,shapes.multipart}
\usepackage{placeins}
\usepackage{hyperref}
\usepackage[capitalise,noabbrev]{cleveref}
\usepackage{url}
\usepackage[labelfont=bf]{caption}
\usepackage{macros}

\usepackage{bm}

\newcommand{\Cw}[1]{C_{#1}}
\newcommand{\yw}[1]{y_{#1}}
\newcommand{\zw}[1]{z_{#1}}
\newcommand{\SAT}{\textsc{Sat}}
\newcommand{\VIOL}{\textsc{Viol}}
\newcommand{\UNK}{\textsc{Unk}}

\title{Runtime Monitoring of Robot Behavior with Model-Checked Differentiable Ternary Logic Networks}

\author{\name Sai Sandeep Damera \email sdamera@umd.edu \\
\name Ryan Matheu \email rmatheu@umd.edu \\
\name John S. Baras \email baras@umd.edu \\
\name Calin Belta \email calin@umd.edu \\
\addr University of Maryland, College Park, USA}

\begin{document}

\maketitle

\begin{abstract}
Rewards for learned robot policies are generally designed for trainability and against reward hacking, not to state the semantic intent of the task. Signal Temporal Logic (STL) states the intent of complex behaviors directly, as requirements over bounded time windows, so a runtime monitor of an STL specification checks what the robot does against what the task demands. An exact online STL monitor decides a bounded specification once the observed prefix settles it, while learned monitors commit earlier with statistical guarantees that are not checked exactly against it. We build learned STL monitors that are model-checked against the exact monitor, and we extend recurrent differentiable ternary logic gate networks (R-DTLGN) in three ways to do so. First, a gating mechanism, a fixed ternary multiplexer on the state update, gives the recurrence an additive path across the unroll and extends the network to long-horizon specifications with nested windows of up to $26$ ticks. Second, we harden the gated network into a finite-state circuit over Kleene's three values and certify it by bounded model checking in the Z3 solver against the exact online monitor, synthesized as a circuit of the same kind. The certified property lets the circuit's eight-trit thermometer code of the robustness err by at most a fixed number of thresholds against a verdict the exact monitor has decided, and $k$-induction extends a certificate to every horizon. A composite, the exact monitor overriding the learned circuit where decided, holds the property for both verdicts by construction. Third, we demonstrate the approach on a Boston Dynamics Spot quadruped running a parkour course and on an aircraft collision-avoidance simulator. On the parkour runs the composite reaches balanced accuracy $0.799$ against an LSTM's $0.793$, and nine standalone circuits are certified within two to four thresholds where satisfaction is decided, eight of them at every horizon. On the aircraft simulator one circuit never votes violation where satisfaction is decided, at every horizon and over every encounter the simulator produces under either of its advisory policies.
\end{abstract}

\section{Introduction}
\label{grdtlgn:sec:introduction}

A quadruped runs a parkour course under a learned policy. An aircraft's collision-avoidance logic issues advisories, the climb or descend commands its pilot is asked to follow. Both systems execute tasks their designers describe declaratively: do not strike the terrain with the body, and comply with an advisory and keep the separation it is meant to produce. A learned policy is trained on a reward, and such rewards are generally designed for trainability and against reward hacking~\citep{ng1999policy,skalse2022defining}, not to state the semantic intent of the task. Signal Temporal Logic (STL) states that intent directly, as requirements over bounded windows, and assigns every tick of a run a satisfaction verdict~\citep{maler2004monitoring,donze2010robust}. The monitor that evaluates the specification is the deployed system's own check on its policy. It has to run online, tick by tick, on the signals the system can observe.

\begin{figure}[t]
  \centering
  \includegraphics[width=\linewidth]{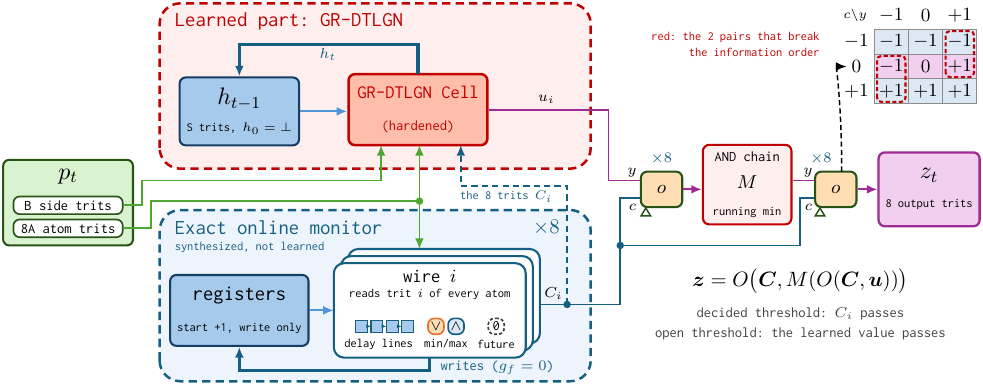}
  \caption{\textbf{The composite monitor.} The learned part is a hardened GR-DTLGN (\cref{grdtlgn:fig:schematic-cell}) started at $\bot$. The exact online monitor is synthesized, not learned, as one circuit per output wire (\cref{grdtlgn:fig:schematic-synthesis}). The learned part reads all of $p_t$ and, dashed, the monitor's eight trits, while the monitor reads only the $8A$ atom trits. Sixteen override gates $o$ pass $C_i$ where the monitor has decided threshold $i$ and the learned value elsewhere, one per wire on the learned part's raw outputs before its AND chain and one per wire after it (\cref{grdtlgn:eq:override}), so the composite is a single ternary circuit. Top right is the truth table of $o$. Its rows $c=\pm1$ are constant, and the red outlines mark the only two pairs of inputs that violate the information order.}
  \label{grdtlgn:fig:schematic-composite}
\end{figure}

An online STL monitor faces a fixed obstacle. A bounded operator such as $\lozenge_{[0,26]}$ reads a window that has not yet elapsed. An exact online evaluator can only propagate the set of robustness values that the observed prefix still allows, an interval $[L,U]$ in the robust-semantics formulation~\citep{deshmukh2017robust}. It abstains on every tick where that interval straddles the verdict boundary. Learned predictive monitors commit on those ticks~\citep{bortolussi2019neural,ma2021predictive,cairoli2023conformal,lindemann2023conformal}. Their guarantees are statistical, and none of them is checked exactly, over every admissible input, against the exact online monitor. A verified monitor that abstains and an accurate monitor that is not verified are the two ends of the current tradeoff.

\noindent\textbf{Three-valued semantics.} We build both ends of that tradeoff from one kind of object, a circuit over Kleene's strong three-valued logic. Ternary values are familiar in machine learning as a storage format. Ternary-weight language models keep every weight in $\{-1,0,+1\}$ to cut memory and to replace multiplication by addition~\citep{ma2024era,prismml2026bonsai2}. There $0$ is the arithmetic zero, a weight that removes its input from a sum. In Kleene's logic the same symbol is the bottom of an information order. It means ``not yet determined'', and the signals carry it, not the weights. One line shows the difference. The product $0\cdot(-1)$ is $0$, while the Kleene conjunction $\min(0,-1)$ is $-1$. The arithmetic zero destroys the other operand, and the unknown yields to any evidence that already settles the question. That is the semantics of an online monitor. The exact monitor's abstention is Kleene's $0$, and the monitor can decide a bounded conjunction with most of its window unobserved because a single $-1$ settles it. A logic gate network whose values live in this logic, and whose gates preserve the information order, can carry ``not yet known'' from its inputs through its state to its verdict. A binary network whose wires are paired into two rails per trit, with gates that keep the fourth code out, is a ternary network written on two wires per trit, and it respects the information order whenever its paired gates are information monotone. A binary network learned over the sixteen Boolean gates one wire at a time, or a continuous recurrent network, can emit a third symbol, but nothing in its architecture makes its computation respect the order. We call a value of $\{-1,0,+1\}$ a trit.

\noindent\textbf{Approach.} We take the recurrent differentiable ternary logic gate network (R-DTLGN) introduced for online STL monitoring~\citep{damera2026stabilityrealizabilityrecurrentpolynomial} and extend it with a fixed ternary multiplexer on the recurrent path (the GR-DTLGN). We harden it into a finite-state circuit over Kleene's domain $\Tset=\{-1,0,+1\}$, and we synthesize the exact online monitor, the reference of the check, as a circuit over the same domain. Because both are ternary circuits, an SMT solver can compare them exactly. This check is the main contribution of the paper.

We pose the property on the code the monitor emits. It is an eight-trit thermometer code of the robustness with thresholds at $\pm 2/17,\pm 6/17,\pm 10/17,\pm 14/17$ of the normalized range, and its two central trits, the verdict pair, carry the verdict. At tolerance bound $b$ the circuit may err by at most $b$ thresholds against a decided verdict, counted from the verdict threshold across zero. Bound $1$ says that the circuit never votes the opposite verdict, bound $0$ is a stronger level statement, and bound $5$ is vacuous. A $0$ on both trits of the verdict pair leaves both verdicts open. It conforms at bound $0$ whatever the reference has decided, and a regressor of the robustness cut into the code never emits it. Bounded model checking answers the property up to a horizon. An unsatisfiable answer is a certificate of the bound up to that horizon, and $k$-induction extends it to every horizon. Unsatisfiability is monotone in $b$. Counterexamples are exact input traces, which we replay in an independent evaluator. A circuit that emits $0$ on both trits of the verdict pair at every tick conforms at every bound. We therefore report every certificate beside the circuit's decisiveness, the share of the reference's decided ticks of that side on which the compared trit takes a definite value, and beside its recall of the decided verdict. For that circuit the recall is $0$, and so is the decisiveness at bounds $0$ and $1$.

From these parts we build two monitors. The first, the one we propose to deploy, is a composite. An override gate passes the exact online monitor's trit wherever the monitor has decided a threshold, and the learned circuit's trit elsewhere. The composite never contradicts a decided threshold, whatever the learned tables are, so it conforms at every bound wherever the monitor has decided or excluded a verdict. The override is itself one of the two-input ternary gates, so the solver checks it on the deployed circuit. For an information-monotone learned part, the learned part's $\SAT$-side certificate at bound $b$ bounds how far any loss of input can move the composite against a $\SAT$ the clean read had decided. We show this for one information-monotone learned part at bounds $1$ to $4$ and every horizon, over the input model of its certificate. On the $\VIOL$ side it suffices that the learned part never emits $+1$ on its raw output gates, and for every composite we report the solver shows this from any state with any input. No loss of input then makes the composite clear a $\VIOL$ threshold where the clean read had decided a hazard, at any bound and at every horizon. The second monitor is the standalone GR-DTLGN, which carries no copy of the reference at run time. We check it against the exact online monitor per bound and side.

\noindent\textbf{Results.} We monitor a quadruped parkour corpus with a platform-hazard specification over collision, body-motion and actuator-exertion atoms. There the composite reaches balanced accuracy $0.799$, against $0.793$ for an LSTM on the real-valued margins and $0.658$ for the exact online monitor alone. Its learned part adds $\VIOL$ commitments on the ticks the monitor leaves open. Nine standalone circuits that read $\SAT$ on the validation runs hold the property where the exact online monitor has decided $\SAT$, at bounds $2$ to $4$. Eight hold it at every horizon, six from every circuit state and two from a closed set, and one holds it for $20$ ticks. A closed set is a set of circuit states proved to contain the start state and to be kept by every admissible tick. We also monitor an aircraft collision-avoidance simulator whose plant is linear once a tick's discrete choices are fixed. There the check runs over a set of input sequences that contains the simulator's encounters. One gated circuit holds the $\SAT$ side at bounds $1$ to $4$ at every horizon, over every encounter the simulator produces under either of its two advisory policies, and three more hold it for the first $15$ ticks of every encounter that obeys the rule logic's allowed-transition table and timing rules, with the plant in exact arithmetic.

\noindent\textbf{Contributions.}
\begin{enumerate}
	\setlength{\itemsep}{2pt} \setlength{\topsep}{2pt}
	\item \emph{An exact check of a learned ternary monitor against the exact online monitor.} We define conformance at a tolerance bound on the thermometer code of the robustness (\cref{grdtlgn:sec:problem}). We show that it is monotone in the bound and vacuous at bound $5$, and we pair every unsatisfiable answer with a decisiveness measurement. We synthesize the exact online monitor as a ternary circuit (\cref{grdtlgn:sec:synthesis}) and answer the property by bounded model checking. We extend the answer to every horizon by $k$-induction over the product machine with a closed set of circuit states. On the aircraft testbed the plant's dynamics enter the solver through a relaxation that contains its encounters.
	\item \emph{A composite ternary monitor, exact where decided and learned elsewhere.} An override gate from the two-input ternary vocabulary joins the synthesized monitor and a learned circuit (\cref{grdtlgn:fig:schematic-composite}) into one circuit. That circuit holds the property at every bound and every horizon by construction, wherever the monitor has decided or excluded a verdict, and the solver checks it end to end. We characterize the two input pairs at which the override breaks the information order. We prove that an information-monotone learned part's $\SAT$-side certificate bounds the composite's degradation under any loss of input, and we give a one-sided corollary that needs no monotonicity. The solver shows the corollary's hypothesis for every composite we report, so none of them clears a $\VIOL$ threshold against a decided hazard under any loss of input.
	\item \emph{Two demonstrations}, a quadruped parkour corpus and an aircraft collision-avoidance simulator. Each compares against the exact online monitor, an LSTM and the constant label, and the parkour corpus also against a binary recurrent logic gate network. They report the certificates the standalone circuits hold, their decisiveness, and the behaviour of every monitor under dropout and noise.
\end{enumerate}

\section{Related Work}
\label{grdtlgn:sec:related}

\paragraph{Online and predictive STL monitoring} Offline evaluators compute the robustness of an STL specification from the complete trajectory~\citep{maler2004monitoring,donze2010robust}. Robust online monitoring~\citep{deshmukh2017robust} propagates an interval of possible robustness values from any prefix. It is sound and abstains wherever the interval straddles the boundary. That interval monitor, adapted to the three-valued closed-prefix semantics of \citet{matheu2026ternarylogicencodingstemporal}, is the reference we check against. Model-based predictive evaluation forward-simulates suffixes and evaluates the specification on the prediction~\citep{yu2024model}, which requires every monitored signal to be endogenous to the dynamics model. Learned predictive monitors commit on open windows and bound their error statistically: classifiers wrapped in conformal prediction~\citep{bortolussi2019neural,cairoli2023conformal,lindemann2023conformal}, and the Bayesian recurrent monitor of \citet{ma2021predictive}, which produces credible regions over future robustness. None of these is checked exactly, over every admissible input, against the exact online monitor.

\paragraph{Differentiable logic gate networks} Deep differentiable logic gate networks~\citep{petersen2022deep} learn a relaxation over the sixteen Boolean gates and take the argmax after training. Convolutional~\citep{petersen2024convolutional} and recurrent Boolean~\citep{buhrer2025recurrent} extensions followed, and Gumbel-softmax straight-through estimation is a competing relaxation~\citep{yousefi2026mind}. Polynomial surrogate training extends the family to the $19{,}683$ two-input ternary gates~\citep{damera2026polynomial}. The ungated recurrent ternary cell, with its stability and realizability theory, was introduced for online STL monitoring~\citep{damera2026stabilityrealizabilityrecurrentpolynomial}. The binary family has no third value in its gate algebra, so an extra bit must carry uncertainty, and nothing in the gates protects its meaning. In ternary-weight networks~\citep{ma2024era,prismml2026bonsai2} the $0$ is the arithmetic zero of a weight and the activations are not ternary. In our circuits the $0$ is a value the circuit computes, the bottom of the information order.

\paragraph{Exact verification of discrete and recurrent networks} SAT and SMT reasoning about discrete networks is established for binarized networks~\citep{amir2021smt}. It is also established for feedforward logic gate networks, where global robustness and fairness are verified as 2-safety hyperproperties~\citep{lgn-verification-kresse25a}. Recurrent networks have been reduced to finite-state machines and model checked as policies~\citep{carr2020verifiable}. Two recurrent networks have been checked against each other by SMT differential verification~\citep{mohammadinejad2021diffrnn}, with the incompleteness that continuous-state verifiers such as Marabou~\citep{wu2024marabou} also face on discrete circuits.

\paragraph{Conformance checking} Conformance between two systems has been quantified by falsification and by Skorokhod-type distances~\citep{abbas2014conformance,deshmukh2015quantifying}, and $\epsilon$-conformance of two neural networks has been posed as a verification problem~\citep{habeeb2024approximate}. Our two machines are a learned ternary circuit and an exact partial monitor. We measure their disagreement at a tolerance bound on the code the circuit emits, and the check is exact. Bounded model checking with $k$-induction~\citep{sheeran2000checking} extends the bounded checks to every horizon wherever the inductive step closes. A certificate that holds because the checked value never occurs is vacuous in the sense of the model-checking literature. We therefore pair every unsatisfiable answer with a reachability query and a decisiveness measurement.

\paragraph{Three-valued semantics} Kleene's strong three-valued logic~\citep{fitting1994kleene}, with its De Morgan algebra structure~\citep{cignoli1975injective}, is the semantics a bounded STL formula induces on an incomplete trace. Our reference adopts the K3 partial-trajectory semantics with closed-prefix Until~\citep{matheu2026ternarylogicencodingstemporal}. Three-valued online observers for the non-nested STL fragment have been implemented in Lustre and proved correct with the Kind~2 model checker and an SMT solver~\citep{bellanger2023towards}. That work verifies a hand-written evaluator. We synthesize the evaluator for a nested fragment as a ternary circuit, check a learned circuit against it, and gain the ticks the evaluator cannot decide.

\paragraph{Runtime assurance} The composite follows the runtime-assurance pattern in which a verified component overrides an unverified one, as in the Simplex architecture~\citep{sha2001using} and in shielding for safe reinforcement learning~\citep{alshiekh2018safe}. Here the override is a two-input ternary gate per output, placed before the learned part's AND chain and again after it, so the solver checks the deployed composite as a single circuit.

\section{Preliminaries}
\label{grdtlgn:sec:preliminaries}

This section fixes notation and states the results the monitor builds on. Proofs appear in the R-DTLGN paper~\citep{damera2026stabilityrealizabilityrecurrentpolynomial}.

\subsection{Signal Temporal Logic and Three-Valued Semantics}
\label{grdtlgn:subsec:stl}

A discrete-time signal is a map $x\colon\N\to\R^n$ sampled at the monitor's tick. Signal Temporal Logic~\citep{maler2004monitoring} specifies properties of such signals through atoms $\mu := f(x(t))\geq 0$, composed by the grammar
\begin{equation*}
\varphi \;:=\; \mu \mid \neg\varphi \mid \varphi_1\wedge\varphi_2 \mid
\square_{[a,b]}\,\varphi \mid \lozenge_{[a,b]}\,\varphi \mid
\varphi_1\,\mathbf{U}_{[a,b]}\,\varphi_2 \mid H_{[a,b]}\,\varphi,
\end{equation*}
with bounded intervals $[a,b]\subset\N$. The past operator $H_{[a,b]}\varphi$ holds at tick $t$ when $\varphi$ holds at every tick of $[t-b,t-a]$. The quantitative semantics assigns a robustness $\rho(\varphi,x,t)\in\R$ through the min/max recursion over the parse tree~\citep{donze2010robust}. We normalize every atom's margin to $[-1,1]$, so $\rho$ lies in $[-1,1]$ as well. Evaluating a bounded future operator at tick $t$ reads the signal up to $t+b$, so a monitor that has seen only the prefix cannot resolve $\rho(\varphi,x,t)$ until the window closes.

Verdicts and every intermediate value live in the ternary domain $\Tset=\{-1,0,+1\}$. Two orders on $\Tset$ do different work. The numerical order $-1\leq 0\leq +1$ is the restriction of the order on $\R$ and governs training. The information order $\sqsubseteq$ places $0$ as the unique bottom $\bot$ below the incomparable elements $\pm 1$. It ranks how much a value commits and governs the hardened circuit. Both orders extend componentwise, with $\bot=(0,\ldots,0)$ the all-unknown vector. A gate $g\colon\Tset^2\to\Tset$ is numerically monotone (NM) or information monotone (IM) when it preserves the corresponding order in both arguments. Of the $3^9=19{,}683$ two-input ternary gates, $172$ are NM and non-constant, $194$ are IM and non-constant, and $17$ belong to both classes. These are AND, OR, the two projections and thirteen further gates. Among them is the consensus gate, which outputs a definite value only when both inputs agree on it. No complement is among them, because negation reverses the numerical order. Bounded STL operators need only NM$\,\cap\,$IM gates in their recurrence~\citep{damera2026stabilityrealizabilityrecurrentpolynomial}.

The label deadband $\delta_{\mathrm{spec}}$ ternarizes the offline robustness: $|\rho|\leq\delta_{\mathrm{spec}}$ reads $\UNK$, otherwise $\sign\rho$, so a value on the edge of the deadband reads $\UNK$. For min/max semantics, ternarizing each atom margin at $\pm\delta_{\mathrm{spec}}$ and evaluating in Kleene logic gives the same verdict as ternarizing $\rho$ at $\pm\delta_{\mathrm{spec}}$~\citep{damera2026stabilityrealizabilityrecurrentpolynomial}.

\subsection{Exact Online Monitor}
\label{grdtlgn:subsec:reference}

\begin{figure}[t]
  \centering
  \includegraphics[width=\linewidth]{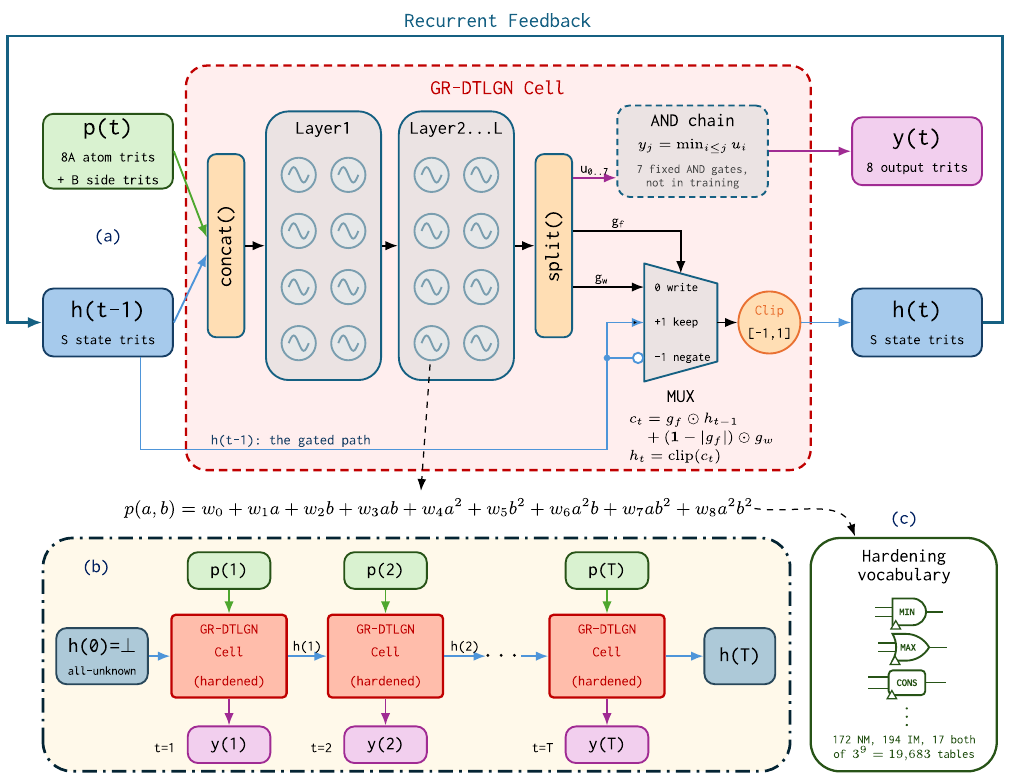}
  \caption{\textbf{The GR-DTLGN cell.} \textbf{(a)}~One stack of $L$ PST layers reads the input $p_t$, $8A$ atom trits and $B$ side-channel trits, together with the state $h_{t-1}$. Its last layer splits into the output gates $u$, the selector $g_f$ and the write candidate $g_w$. A fixed multiplexer keeps ($g_f=+1$), negates ($g_f=-1$) or overwrites ($g_f=0$) each state trit. The dashed AND chain is fixed and outside the training pass, which reads $u$, and turns $u$ into the monotone code $y_t$ of $\rho$. \textbf{(b)}~The hardened cell unrolled from $h_0=\bot$, the form that bounded model checking encodes. \textbf{(c)}~Each neuron's polynomial can take any of the $3^9=19{,}683$ two-input tables. Hardening restricts it to one vocabulary, the $172$ non-constant numerically monotone gates in the main experiments, and the $194$ information-monotone gates or the $17$ in both classes in \cref{grdtlgn:app:variants}. The three gates drawn lie in all three.}
  \label{grdtlgn:fig:schematic-cell}
\end{figure}

Certifying a causal monitor needs a reference that is itself defined on prefixes. We use the exact online monitor. Given the observed prefix $\sigma_{0:k}$, it propagates through the parse tree the interval $[L_k(t),U_k(t)]$ of robustness values that every completion of the prefix still allows for the anchor $t$. It follows the robust-semantics formulation~\citep{deshmukh2017robust}, with Kleene $\min$ and $\max$ and the closed-prefix Until expansion
\begin{equation}
\mathbf{U}_{[a,b]}(\varphi_1,\varphi_2,t)
=\bigvee_{\tau=t+a}^{t+b}\Big(\varphi_2(\tau)\wedge\bigwedge_{s=t}^{\tau}\varphi_1(s)\Big)
\label{grdtlgn:eq:until}
\end{equation}
of the three-valued semantics of \citet{matheu2026ternarylogicencodingstemporal}. An unobserved sample contributes the whole range $[-1,1]$, and a completion of the prefix keeps the observed samples and sets every unobserved one to any value in $[-1,1]$. For a fixed anchor the interval never widens as $k$ grows, so a decision about that anchor, once made, is never retracted. For a formula without negation, which includes both specifications of this paper, the interval is sound under every input model, because every admissible completion is a completion and its robustness lies in the interval. It is also tight. Its endpoints are the robustness of the completions that set every unobserved sample to $-1$ and to $+1$, and every value between them is the robustness of some completion. The monitor therefore decides each threshold and each verdict at the earliest tick at which every completion of the prefix forces it, and no function of the prefix that is correct on every completion decides earlier. The monitor decides the verdict at tick $k$ when the interval clears the deadband: $\SAT$ when $L_k>\delta_{\mathrm{spec}}$, $\VIOL$ when $U_k<-\delta_{\mathrm{spec}}$, and $\UNK$ otherwise. Its $\UNK$ is indeterminacy, the statement that the prefix forces neither verdict, and it is not an error. The monitor decides at the first tick when one observation suffices, for instance when a conjunction of atoms already holds and every remaining obligation can be met by the observed sample. Anchors before tick $0$ read $\mathrm{TRUE}$, so a past window that reaches before the start holds vacuously. For both specifications of this paper this is the same as reading every atom before tick $0$ as $+1$, the form the parkour solver encoding uses. Each operand of their outer past window reads $+1$ at an anchor whose atoms are all $+1$, and it reads no atom before its own anchor.

\subsection{Polynomial Surrogate Training and the R-DTLGN}
\label{grdtlgn:subsec:rdtlgn}

Polynomial surrogate training (PST)~\citep{damera2026polynomial} represents each two-input ternary gate by the degree-$(2,2)$ polynomial $p_{\bm w}(a,b)=\bm w^\top\bm m(a,b)$ with monomial basis $\bm m(a,b)=[1,a,b,ab,a^2,b^2,a^2b,ab^2,a^2b^2]^\top$ and nine coefficients. The $9\times 9$ Vandermonde matrix $V$ that evaluates $\bm m$ on the grid $\Tset^2$ is invertible, so coefficients and ternary truth tables are in bijection. A network stacks such neurons in $L$ layers over a fixed pairwise wiring. A clip to $[-1,1]$ after each evaluation preserves the grid points. Training adds to the task loss a commitment term, the squared distance of each of the nine table values $x=(V\bm w)_i$ to the nearest ternary value, annealed in with a schedule $\lambda(s)$~\citep{damera2026polynomial}. Per-neuron rounding $\bm w^{\mathrm{hard}}=V^{-1}\roundT(V\bm w)$ is exact in the feedforward case. In recurrence it is the warm start of trajectory distillation (\cref{grdtlgn:subsec:distillation}) and never the hardened circuit.

The recurrent cell (R-DTLGN)~\citep{damera2026stabilityrealizabilityrecurrentpolynomial} feeds the current input trits and the previous state $h_{t-1}\in\Tset^S$ through such a network. It splits the output into the next state and the output trits, and it starts at $h_0=\bot$, the all-unknown state of no prior commitment. Two of its results carry over. A cell composed of non-constant IM gates satisfies principled abstention, $F(\bot,\bot)=\bot$, and input-certainty monotonicity: replacing any input trit by $0$ can only make outputs less determined, never flip them. Both are proved for cells whose every gate is IM. Input-certainty monotonicity holds over whole runs and from any two start states ordered in the information order. If $\sigma'\sqsubseteq\sigma$ tick by tick and $h'_0\sqsubseteq h_0$, every state and output trit of the run on $\sigma'$ from $h'_0$ lies below the corresponding trit of the run on $\sigma$ from $h_0$, by induction on the tick. A single non-IM gate on a path from the input or the state to an output can flip that output when an input drops to $0$. Once the vocabulary is restricted to IM gates, both hold independently of the learned parameters. For a hardened circuit they therefore follow from the vocabulary it was hardened in, not from the share of its gates that happen to be information monotone. For an IM cell under a constant input, Kleene initialization from $\bot$ reaches the least fixed point in at most $S$ steps. This is why the cell must start at $h_0=\bot$. The state bound $S\geq B(\varphi)$, with $B$ the state complexity of the R-DTLGN paper (\cref{grdtlgn:sec:synthesis}), is sufficient and not necessary.

\section{Gated Recurrent Cell and Thermometer Codes}
\label{grdtlgn:sec:cell}

The learned monitor is a recurrent ternary circuit between two thermometer codes. Each atom of the specification enters as eight trits, one per threshold of its normalized margin. The robustness leaves as eight trits, one per threshold of $\rho$. Between them a gated ternary cell carries the state. \cref{grdtlgn:fig:schematic-cell} summarizes the object.

\subsection{Input Encoding}
\label{grdtlgn:subsec:thermometer}

\begin{wrapfigure}{R}{0.28\textwidth}
  \vspace{-10pt}
  \centering
  \includegraphics[width=\linewidth]{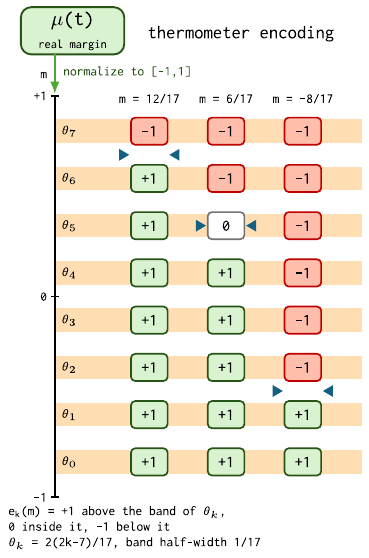}
  \caption{Thermometer encoding of one atom. The margin $m$ is read against eight thresholds $\theta_k$ with bands of half-width $1/17$ (shaded). Trits fill from the bottom up to $m$, and a margin inside a band leaves that trit at $0$.}
  \label{grdtlgn:fig:wrap-encoding}
\end{wrapfigure}

We read each atom margin $m\in[-1,1]$ against $K=8$ thresholds at the odd multiples of $2/17$, $\theta_0<\cdots<\theta_7$, each surrounded by a band of half-width $\delta_{\mathrm{enc}}=1/17$. The eight bands and the nine gaps between them cut $[-1,1]$ into seventeen intervals of width $2/17$ (\cref{grdtlgn:fig:wrap-encoding}). The $k$th trit is $e_k(m)=+1$ when $m$ lies above the band around $\theta_k$, $-1$ when it lies below, and $0$ inside that band. The code is unary: $e_k(m)=+1$ implies $e_i(m)=+1$ for every $i<k$. The map $e$ is information monotone in the margin's precision. A perturbation of $m$ that stays within one band moves at most the one trit whose threshold it crosses to $0$, and it flips no sign. The encoded reading becomes one level less determined and never wrong. This immunity belongs to the encoder and does not depend on the specification.

We snap the label deadband to a band edge of the code, $\delta_{\mathrm{spec}}=3/17$, the same value for every specification of \cref{grdtlgn:sec:experiments}. The ternary value of an atom at deadband $\delta_{\mathrm{spec}}$ is then read from the pair of trits at $\pm 2/17$. It is $+1$ when the trit at $+2/17$ is $+1$, $-1$ when the trit at $-2/17$ is $-1$, and $0$ otherwise. The exact online monitor reads its atoms from the same trits the circuit reads, and inside that trit's band it reads $\UNK$. That widening is sound, since it never produces a sign the offline label does not have (\cref{grdtlgn:prop:widening}). The full input at tick $t$ is $p_t\in\Tset^{8A+B}$. It holds the $8A$ thermometer trits of the $A$ atoms and $B$ side-channel trits. Each side-channel trit stands for one observable of the corpus and is ternarized with an encoder band of $1/3$. The exact online monitor reads only the $8A$ atom trits. For the circuits of \cref{grdtlgn:sec:experiments}, $A=7$ and $B=30$, so $p_t$ has $86$ trits.

\subsection{Gated State Update}
\label{grdtlgn:subsec:gating}

One stack of PST layers reads $[p_t;h_{t-1}]$, and its last layer emits a selector $g_f\in\Tset^S$ and a write candidate $g_w\in\Tset^S$ beside the eight output gates of \cref{grdtlgn:subsec:output-code}. The new state is produced by a fixed multiplexer,
\begin{equation}
c_t=g_f\odot h_{t-1}+(\mathbf{1}-|g_f|)\odot g_w,
\qquad
h_t=\clip(c_t),
\label{grdtlgn:eq:mux}
\end{equation}
with $\odot$ and $|\cdot|$ componentwise. At ternary values the three cases are exact operations on each trit: $g_f=+1$ keeps the previous trit, $g_f=-1$ negates it, and $g_f=0$ writes the candidate. From $h_0=\bot$ only a write loads a definite value, so every commitment the state ever holds entered through a write. Differentiating \cref{grdtlgn:eq:mux} in $h_{t-1}$ gives a direct term $\diag(g_f)$ beside the terms through the stack. This is an additive path across the unroll that the ungated cell lacks, the same rationale as the constant error carousel of the LSTM~\citep{hochreiter1997long}. The multiplexer is not information monotone as a function of its selector. Refining $g_f$ from $0$ to $+1$ with $h_{t-1}=+1$ and $g_w=-1$ moves the output from $-1$ to $+1$. Its negate case is antitone in $h_{t-1}$, so it is not numerically monotone either. The multiplexer sits on every recurrent path, so the information monotonicity of a gated cell as a whole comes from a check on the hardened circuit and not from the architecture. The two-copy queries of \cref{grdtlgn:app:noise} are such a check, and the guarantees of \cref{grdtlgn:subsec:rdtlgn} hold for a hardened gated circuit where it shows them. A query over one tick on two copies of the circuit, with both states free and the second copy's input and state below the first's, settles it at every horizon. If that query is unsatisfiable, the cell is information monotone, and the guarantees hold from every pair of ordered start states.

\subsection{Output Encoding}
\label{grdtlgn:subsec:output-code}

\begin{wrapfigure}{R}{0.26\textwidth}
  \vspace{-10pt}
  \centering
  \includegraphics[width=\linewidth]{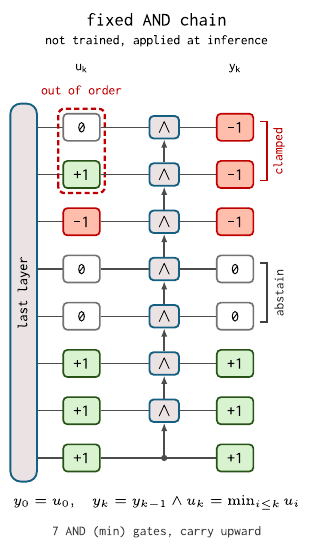}
  \caption{The fixed AND chain at inference. Seven AND gates clamp each raw wire $u_k$ to at most the chained wire below it, so the out-of-order wires $6$ and $7$ leave at $-1$. The zeros on the verdict pair (wires $3$ and $4$) pass unchanged, an abstention.}
  \label{grdtlgn:fig:wrap-chain}
\end{wrapfigure}

The last layer of the stack emits eight output gates $u_0,\ldots,u_7$, one per threshold
\begin{equation}
\theta_j=\frac{2(2j-7)}{17},\qquad j=0,\ldots,7,
\label{grdtlgn:eq:thresholds}
\end{equation}
that is, $\pm 2/17,\pm 6/17,\pm 10/17,\pm 14/17$. A fixed AND chain makes the code monotone,
\begin{equation}
\yw{j}=\min_{i\leq j} u_i ,
\label{grdtlgn:eq:chain}
\end{equation}
so a $+1$ at a higher threshold forces $+1$ at every lower one, and the eight chained trits $\yw{0},\ldots,\yw{7}$ form a unary code of $\rho$. We read the chained code as a claim about the set of robustness values the circuit still considers possible. The trit $\yw{j}$ reads $+1$ when that set lies above the band of $\theta_j$, $-1$ when it lies below, and $0$ when the circuit leaves the question at $\theta_j$ open. A code with a single $0$ places $\rho$ in or near one band, as the thermometer code of a point estimate does. A code with several zeros claims only an interval, and a code with $0$ on both trits of the verdict pair leaves both verdicts open. The two trits at $\pm 2/17$ are the verdict pair. The circuit says $\SAT$ when $\yw{4}=+1$, $\VIOL$ when $\yw{3}=-1$, and abstains otherwise. The outer band edges of the pair, $\pm 3/17$, are exactly $\delta_{\mathrm{spec}}$. The chain is fixed and not learned (\cref{grdtlgn:fig:wrap-chain}). Hardening, every error figure and every solver query read the chained trits, and the solver confirms the chain. For the hardened circuits of \cref{grdtlgn:sec:experiments} the query ``two adjacent chained trits are out of order'' is unsatisfiable on all seven pairs.

The exact online monitor decides the same eight questions from its interval. Its trit $\Cw{j}(k)$ is $+1$ when $L_k$ lies above the band of $\theta_j$, $-1$ when $U_k$ lies below it, and $0$ otherwise. Its code is monotone by construction. For a formula without negation this is also what the monitor computes in Kleene logic from the input trits, wire by wire, so the two descriptions of the monitor are one function. It is the same reading applied to the exact interval $[L_k,U_k]$, so a zero of either machine states that the question at $\theta_j$ is open. The two differ in why it is open. The reference leaves it open because some completion of the prefix still places $\rho$ inside the band of $\theta_j$, and the circuit leaves it open because it has not committed. The certificate never asks the circuit to reproduce a reference $0$.

\subsection{Role of the Unknown Value}
\label{grdtlgn:subsec:abstention}

The third value now has one meaning at three places. It is the bottom $\bot$ of the information order. At the input a $0$ trit is a sound widening of an atom's reading. In the state, $\bot$ is the point of no commitment from which the monitor starts, and an IM cell that loses its inputs holds at every later tick only commitments it would also hold with them. At the output a $0$ leaves a threshold's question open, and on the verdict pair it is an abstention.
\begin{prop}[Soundness of the input widening]
\label{grdtlgn:prop:widening}
Let $m$ and $m'$ be two margins of the same atom with $|m-m'|\leq\delta_{\mathrm{enc}}$. Then $e(m)$ and $e(m')$ differ in at most one trit, and where they differ one of them is $0$. Consequently the exact online monitor's decided values on the two readings agree wherever both are decided, and the offline label ternarized at $\delta_{\mathrm{spec}}=3/17$ is never contradicted by the trit reading at $\pm 2/17$.
\end{prop}
The proof is the unary structure of $e$ and the information monotonicity of Kleene $\min$ and $\max$. It extends to simultaneous perturbations of many atoms at many ticks. Two readings whose margins differ by at most $\delta_{\mathrm{enc}}$ per atom have no trit at $+1$ in one and $-1$ in the other. Their join therefore exists, and the reference's decided outputs on both agree with its output on the join. For a hardened circuit the corresponding guarantees are those of \cref{grdtlgn:subsec:rdtlgn}, which hold when every gate on the paths from the input and the state to the outputs is information monotone. The gated cell's multiplexer is not information monotone, and the unrestricted hardening leaves $30$ to $36\%$ of the learned gates in NM$\,\cap\,$IM. For the standalone circuits of this paper abstention is therefore a trained behaviour, and decisiveness measures it. The codes guarantee the meaning of $0$ at the boundary of the monitor without conditions. A binary logic gate network~\citep{petersen2022deep} can represent the three values with two bits per threshold, as our solver encoding does. Restricted to AND and OR on two rails per trit, it keeps the order of the rails at the price of negation, and it can then assert both verdicts at once. Keeping the three values and the information order together ties its gates in pairs, and the pairs that do so are exactly the information-monotone ternary gates written on two rails. A continuous recurrent network can emit a third symbol. A thresholded affine unit over trits respects the information order exactly when each of its decisions clears the threshold by more than the total weight of the inputs still unknown. In such a network the order is a property of the trained weights and not of the architecture. The verdict pair makes the difference concrete.
\begin{prop}[The both-zero pair]
\label{grdtlgn:prop:pair}
Of the six values the chained pair can take, only the value with both trits at $0$, ``both verdicts remain possible'', conforms at bound $0$ for both verdicts whatever the reference has decided. A scalar estimate of $\rho$ cut into the code, which is what a regressor produces, has at most one zero and never emits that value.
\end{prop}
The first claim is an enumeration of the six pair values against \cref{grdtlgn:def:tolerance}. The second holds because two thresholds' bands are disjoint, so a single number lies inside at most one of them, while the eight output gates are not so limited.

\section{Problem Statement}
\label{grdtlgn:sec:problem}

The monitoring task is causal. At each tick the monitor sees $p_{0:k}$ and its own state and emits the chained code $\yw{0:7}(k)$. Two targets are unusable. Agreement with the offline verdict at every tick is unsatisfiable, because a causal function cannot match verdicts that depend on the unseen suffix. Equivalence with the exact online monitor asks too much, since it would force the circuit to abstain wherever the reference does. The usable target lies between them, and a tolerance bound parametrizes it.

\begin{definition}[Conformance at a tolerance bound]
\label{grdtlgn:def:tolerance}
Let both machines read the same admissible input trace $\sigma$ from tick $0$. Its codes are images of the encoder, and it obeys the input model's relations. The circuit starts all-unknown, $h_0=\bot$. The exact online monitor's value $\Cw{j}(k)$ is its decided trit on wire $j$ at tick $k$ for the anchor $k$, computed from $\sigma_{0:k}$ with every tick before tick $0$ read as $\mathrm{TRUE}$ (\cref{grdtlgn:subsec:reference}). The monitor holds no other state. The monitor decides a wire of the verdict pair in four ways, and each gives one clause. The hardened circuit conforms at tolerance bound $b\in\{0,\ldots,4\}$ on the $\SAT$ side up to horizon $T$ if there is no $\sigma$ and no $k<T$ with
\begin{equation}
\Cw{4}(k)=+1 \;\wedge\; \yw{4-b}(k)=-1 ,
\label{grdtlgn:eq:sat-side}
\end{equation}
and on the $\VIOL$ side if there is no $\sigma$ and no $k<T$ with
\begin{equation}
\Cw{3}(k)=-1 \;\wedge\; \yw{3+b}(k)=+1 .
\label{grdtlgn:eq:viol-side}
\end{equation}
Where the monitor has excluded a verdict, the circuit conforms at bound $b\in\{0,\ldots,3\}$ to the excluded-$\VIOL$ clause up to horizon $T$ if there is no $\sigma$ and no $k<T$ with
\begin{equation}
\Cw{3}(k)=+1 \;\wedge\; \yw{3-b}(k)=-1 ,
\label{grdtlgn:eq:viol-excluded}
\end{equation}
and to the excluded-$\SAT$ clause if there is none with
\begin{equation}
\Cw{4}(k)=-1 \;\wedge\; \yw{4+b}(k)=+1 .
\label{grdtlgn:eq:sat-excluded}
\end{equation}
\end{definition}
At bound $b$ the circuit may err by up to $b$ thresholds of the code against the decided verdict, counted from the verdict threshold across zero. Bound $1$ is the plain statement that the circuit never votes the opposite verdict where the reference has decided one. On the $\SAT$ side it forbids $\yw{3}=-1$, which is exactly the $\VIOL$ vote. Bound $0$ is strictly stronger. Of the six values the chained pair $(\yw{3},\yw{4})$ can take, it admits on the $\SAT$ side the three values $(+1,+1)$, $(+1,0)$ and $(0,0)$. It therefore also forbids $(0,-1)$ and $(+1,-1)$. These abstain on the verdict but place $\rho$ below the band of $+2/17$ where the reference has placed it above. Bound $5$ compares no trit and holds vacuously. Because the chained code is monotone, $\yw{4-b}=-1$ implies $\yw{4-b'}=-1$ for every $b'<b$. Unsatisfiability at bound $b$ therefore implies it at every larger bound, and every circuit has a smallest certified bound per side. The two sides need not share a bound.

At bound $0$ the two excluded-verdict clauses, \cref{grdtlgn:eq:viol-excluded,grdtlgn:eq:sat-excluded}, say that the circuit never votes a verdict the monitor has already ruled out. It casts no $\VIOL$ vote where every completion has $\rho>-1/17$, and no $\SAT$ vote where every completion has $\rho<1/17$. At bound $b$ they forbid a claim that $\rho$ lies below $-(3+4b)/17$ against an excluded $\VIOL$, and above $(3+4b)/17$ against an excluded $\SAT$. Together the four clauses at bound $0$ say that on the verdict pair the circuit never takes the sign opposite to a wire the monitor has decided. On a tick where the monitor holds $\rho$ strictly between the two verdict bands, with the pair $(\Cw{3},\Cw{4})=(+1,-1)$, only the two excluded-verdict clauses apply, and together they admit only the four abstaining values of the circuit's pair. A bound $4$ on these two clauses would name wire $-1$ or wire $8$, which the code does not have, so it compares no trit and holds vacuously, as bound $5$ does on the first two.
\begin{prop}[Relations between the clauses]
\label{grdtlgn:prop:clauses}
For every circuit and every $b\in\{0,\ldots,3\}$, the excluded-$\VIOL$ clause at bound $b$ implies the $\SAT$ clause at bound $b+1$, and the excluded-$\SAT$ clause at bound $b$ implies the $\VIOL$ clause at bound $b+1$, at every horizon. For a circuit whose output passes the AND chain, each clause at bound $b$ implies the same clause at every larger bound, and a circuit whose verdict pair reads $(0,0)$ conforms to all four clauses at every bound.
\end{prop}
\begin{proof}
A violation of the $\SAT$ clause at bound $b+1$ has $\Cw{4}(k)=+1$ and $\yw{3-b}(k)=-1$. The monitor's code is ordered, so $\Cw{3}(k)\geq\Cw{4}(k)=+1$, and the same $\sigma$ and $k$ violate the excluded-$\VIOL$ clause at bound $b$. A violation of the $\VIOL$ clause at bound $b+1$ has $\Cw{3}(k)=-1$ and $\yw{4+b}(k)=+1$, and $\Cw{4}(k)\leq\Cw{3}(k)=-1$ makes it a violation of the excluded-$\SAT$ clause at bound $b$. Neither argument uses the circuit, the input model or the horizon. On a chained circuit $\yw{0}\geq\cdots\geq\yw{7}$, so for $b'>b$ the value $\yw{3-b'}=-1$ forces $\yw{3-b}=-1$ and $\yw{4+b'}=+1$ forces $\yw{4+b}=+1$, and a violation at $b'$ is one at $b$. If $\yw{3}=\yw{4}=0$, the order keeps every wire below the pair at $0$ or $+1$ and every wire above it at $0$ or $-1$. No clause that forbids $-1$ compares a wire above the pair, and no clause that forbids $+1$ compares a wire below it, so no compared wire takes its forbidden value, whatever the monitor has decided.
\end{proof}

\begin{prop}[Vacuity and the decisiveness witness]
\label{grdtlgn:prop:vacuity}
A circuit whose compared trit never takes the forbidden value of a clause conforms to that clause at that bound whatever the reference says. In particular a circuit that emits $0$ on both trits of the verdict pair at every tick conforms to all four clauses at every bound. A circuit constant at $\VIOL$ conforms to the $\VIOL$ clause at bound $0$, and it violates the excluded-$\VIOL$ clause at bound $0$ on every tick at which the monitor has excluded $\VIOL$.
\end{prop}
The chain gives the both-zero case (\cref{grdtlgn:prop:clauses}). A $0$ on both trits of the pair keeps the trits at the lower thresholds at $0$ or $+1$ and those at the higher thresholds at $0$ or $-1$, so no compared trit takes its forbidden value. We therefore report an unsatisfiable answer together with the reachability of the forbidden value on the compared trit and with the circuit's decisiveness at that bound. On the $\SAT$ side at bound $b$, decisiveness is the share of the reference's decided-$\SAT$ ticks on which the compared trit $\yw{4-b}$ takes a definite value, and the $\VIOL$ side is symmetric. A certificate at decisiveness $0$ is vacuous, and we report it as such. Decisiveness shows that the compared trit commits. Beside it we report the circuit's recall of $\SAT$ on the decided-$\SAT$ ticks and its share of decided ticks with the opposite verdict. A certificate on a circuit that never reads $\SAT$ is then visible as one. Abstention is free under the property, and we state its price beside every certificate.

The synthesized exact online monitor meets the target at bound $0$ on all four clauses (\cref{grdtlgn:prop:satisfiable}).

\section{Synthesizing the Exact Online Monitor}
\label{grdtlgn:sec:synthesis}

\begin{figure}[t]
  \centering
  \includegraphics[width=0.75\linewidth]{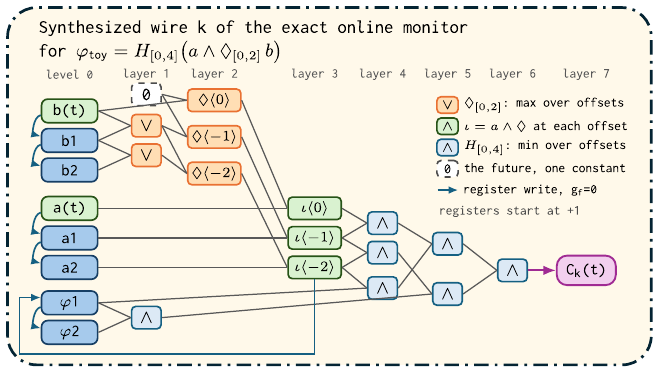}
  \caption{\textbf{Synthesized wire $k$ of the exact online monitor} for $\varphi_{\mathrm{toy}}=H_{[0,4]}(a\wedge\lozenge_{[0,2]}b)$, with six register trits, fifteen $\min$ or $\max$ gates in six layers, and the constant $0$ for the unobserved future. The inner term $\iota$ still reads the future at offsets $0$ and $-1$ and is recomputed every tick. At offset $-2$ it is settled and written into $\varphi 1$, so $\varphi 1$ and $\varphi 2$ hold offsets $-3$ and $-4$. Teal arrows are register writes.}
  \label{grdtlgn:fig:schematic-synthesis}
\end{figure}

The exact online monitor is itself a ternary circuit, which lets the solver treat it and a learned monitor as one object. The R-DTLGN paper~\citep{damera2026stabilityrealizabilityrecurrentpolynomial} shows that a cell with $S\geq B(\varphi)$ state trits can compute the monitoring function, a bound that is sufficient and not necessary. Its argument counts one shift register of length $w$ per temporal operator and two for an until. Each register holds the last $w$ evaluations of its operand, and AND and OR gates read it. The state complexity $B(\varphi)$ is their sum over the parse tree. That argument builds no circuit, and we synthesize one here.

The specifications of \cref{grdtlgn:sec:experiments} have a past window of $25$ ticks as their outermost operator. Their read at tick $k$ touches the atoms at ticks $k-25$ to $k$ and no others. A history of the inputs of the $25$ previous ticks, together with the current input and a Kleene tree of $\min$ and $\max$ over the $26$, therefore realizes the monitor exactly. This history form is the one the solver encodes (\cref{grdtlgn:subsec:bmc}). \cref{grdtlgn:fig:schematic-synthesis} draws one output wire of a synthesized realization gate by gate, for a toy formula. The state complexity is the reference point for sizing the learned cell. The register realization of the hazard specification of \cref{grdtlgn:sec:experiments} takes $800$ state trits for its eight thresholds, and the learned cell keeps $32$. A past window that reaches before tick $0$ holds vacuously (\cref{grdtlgn:subsec:reference}). In the register realization this is a past operator's register initialized at $+1$. The learned cell starts at the all-unknown state (\cref{grdtlgn:subsec:rdtlgn}).

The synthesized circuit is also the witness that the target of \cref{grdtlgn:def:tolerance} can be met.
\begin{prop}[Satisfiability of the target]
\label{grdtlgn:prop:satisfiable}
The finite-state realization of the exact online monitor conforms at bound $0$ to all four clauses of \cref{grdtlgn:def:tolerance} at every horizon, with decisiveness $1$ on the decided ticks.
\end{prop}
The target is therefore attainable, and a satisfiable query on a hardened circuit marks a defect of training, hardening or capacity, with an exact trace as its witness.

\section{Composite Monitor}
\label{grdtlgn:sec:composite}

The standalone circuit has to learn never to contradict the exact online monitor, and the solver checks whether it did. The composite has the same property by construction, on all four clauses of \cref{grdtlgn:def:tolerance} at every bound (\cref{grdtlgn:fig:schematic-composite}). For each output threshold, an override gate passes the monitor's trit where the monitor has decided that threshold and the learned trit where it has not. The composite applies it twice, to the learned part's raw output gates $\bm u$ before its AND chain and again to the chained word after it,
\begin{equation}
\bm z=O\big(\bm C,M(O(\bm C,\bm u))\big),\quad
o(c,y)=\begin{cases} c, & c\neq 0,\\ y, & c=0,\end{cases}
\quad\text{equivalently}\quad
\bm z=\bm C+(\mathbf 1-|\bm C|)\odot M\big(\bm C+(\mathbf 1-|\bm C|)\odot\bm u\big) .
\label{grdtlgn:eq:override}
\end{equation}
Here $O(\bm C,\bm v)$ applies $o$ to $\Cw{i}$ and $v_i$ on every wire $i$, and $M(\bm v)_j=\min_{i\leq j}v_i$ is the AND chain of \cref{grdtlgn:eq:chain}. The chain reads the overridden word, so a learned value on a decided threshold never reaches an undecided one. This is the trial-function construction of \citet{lagaris1998artificial}. There a trial solution $A+B\cdot N$ carries the boundary data in $A$ and a factor $B$ that vanishes on the boundary, so the boundary conditions hold for any network $N$. Here the boundary is the set of decided thresholds, recomputed at every tick from the observed prefix. $\bm C$ is the data on it, and $\mathbf 1-|\bm C|$ vanishes there. Because $o$ is itself one of the $19{,}683$ two-input gates, the composite is again a single ternary circuit.

Two consequences follow from \cref{grdtlgn:eq:override}. On decided thresholds the output equals the monitor's for every input and every horizon, whatever the learned tables are. Hardening cannot change it, because nothing on that path is learned. In training the AND chain is not in the pass (\cref{grdtlgn:subsec:training}), so the two overrides act as one on the raw outputs, $\bm C+(\mathbf 1-|\bm C|)\odot\bm u$. Its derivative $(\mathbf 1-|\bm C|)\odot\partial\bm u/\partial\theta$ vanishes on decided thresholds, so the learned part trains only where the monitor is silent. We give it the monitor's eight trits as additional inputs, so it need not rebuild the monitor's registers in its own state.

The monitor's input history and Kleene tree, the override gates and the learned circuit are all ternary gates and stored trits. The solver therefore checks the deployed composite itself rather than a model of it. The first check is the wiring. From any pair of states, on a decided threshold the composite's output equals the monitor's trit, and the one-step query for a difference is unsatisfiable when the composition is built as stated. The base case and the inductive step of \cref{grdtlgn:subsec:bmc} then run on the composite unchanged.

Beyond the wiring, the learned part's own certificate acquires an operational meaning inside the composite. Write $\zw{i}$ for the composite's output on wire $i$, so $\zw{i}=\Cw{i}$ where $\Cw{i}\neq 0$ and $\zw{i}=\min_{j\leq i}o(\Cw{j},u_j)$ otherwise. Write $\yw{i}=\min_{j\leq i}u_j$ for the learned part's own chained code, and $\sigma'\sqsubseteq\sigma$ for a trace obtained from $\sigma$ by dropping input trits to $0$.
\begin{prop}[Graceful degradation of the composite]
\label{grdtlgn:prop:degradation}
Let the learned part be information monotone in its input trace, that is, every learned gate and, if the cell has one, its multiplexer information monotone and the start state all-unknown, and let $\sigma$ be admissible. If the learned part conforms at bound $b$ on the $\SAT$ side at $\sigma$ (\cref{grdtlgn:def:tolerance}), then at every tick $k$ of the certified horizon, $\Cw{4}(k;\sigma)=+1$ implies $\zw{4-b}(k;\sigma')\neq -1$ for every $\sigma'\sqsubseteq\sigma$. On the $\VIOL$ side, if the learned part never emits $+1$ on its raw wire $3+b$ at the ticks of $\sigma$ where $\Cw{3}=-1$, then at every tick $k$, $\Cw{3}(k;\sigma)=-1$ implies $\zw{3+b}(k;\sigma')\neq +1$ for every $\sigma'\sqsubseteq\sigma$.
\end{prop}
\begin{proof}
The exact online monitor is information monotone in its trits, so $\bm C(\sigma')\sqsubseteq\bm C(\sigma)$. The learned part reads $\bm C(\sigma')$ beside $\sigma'$, so its information monotonicity gives $u_j(\sigma')\sqsubseteq u_j(\sigma)$ on every wire $j$. On the $\SAT$ side, $\Cw{4}(\sigma)=+1$ gives $\Cw{j}(\sigma)=+1$ for every $j\leq 4$ because the reference code is monotone along the thresholds, so $\Cw{j}(\sigma')\in\{0,+1\}$. If $\Cw{4-b}(\sigma')=+1$, so is $\zw{4-b}(\sigma')$. Otherwise $\zw{4-b}(\sigma')=\min_{j\leq 4-b}o(\Cw{j}(\sigma'),u_j(\sigma'))$. Conformance gives $\yw{4-b}(\sigma)\neq-1$, so $u_j(\sigma)\neq-1$ for every $j\leq 4-b$, and $u_j(\sigma')\in\{0,u_j(\sigma)\}$ is not $-1$ either. Every term of the minimum is $+1$ or $u_j(\sigma')$, so the minimum is not $-1$. On the $\VIOL$ side, $\Cw{3}(\sigma)=-1$ gives $\Cw{3+b}(\sigma)=-1$, so $\Cw{3+b}(\sigma')\in\{0,-1\}$. If it is $-1$, so is $\zw{3+b}(\sigma')$. Otherwise the inner override leaves wire $3+b$ at $u_{3+b}(\sigma')\in\{0,u_{3+b}(\sigma)\}$, which is not $+1$, and a running minimum is at most its last argument, so $\zw{3+b}(\sigma')\leq u_{3+b}(\sigma')\leq 0$.
\end{proof}
For an information-monotone learned part, a $\SAT$-side certificate at bound $b$ therefore limits what any loss of input can do to the composed monitor. Within the certificate's horizon, the composite never moves more than $b$ thresholds against a $\SAT$ the clean causal read had decided. On the $\VIOL$ side the same holds at every tick for any learned part that never emits $+1$ on its raw wire $3+b$ (\cref{grdtlgn:cor:one-sided}). With an information-monotone ungated circuit as its learned part, the composite holds the $\VIOL$ side at every bound under any loss of input. It holds the $\SAT$ side under any loss of input at bounds $1$ to $4$ and every horizon, over the input model of the circuit's certificate (\cref{grdtlgn:subsec:exp-composite}).

The override gate $o$ is numerically monotone and violates the information order at exactly two pairs of inputs, where $c$ rises from $0$ to $\pm1$ while $y$ holds the opposite sign. Read in the direction of lost input, these two pairs, at either layer of overrides, are the ways the override can turn a dropout into a flip. A decided trit of the monitor falls to $0$ and hands the threshold to a learned value of the opposite sign. The hypotheses of \cref{grdtlgn:prop:degradation} rule both out up to the bound, on the $\SAT$ side within the certificate's horizon.

One case needs no information monotonicity of the learned part at all.
\begin{corollary}[A one-sided learned part]
\label{grdtlgn:cor:one-sided}
If the learned part never emits $+1$ on its raw wire $3+b$, then $\Cw{3}(k;\sigma)=-1$ implies $\zw{3+b}(k;\sigma')\neq+1$ at every tick $k$, for every admissible $\sigma$ and every $\sigma'\sqsubseteq\sigma$.
\end{corollary}
\begin{proof}
$\Cw{3}(\sigma)=-1$ gives $\Cw{3+b}(\sigma)=-1$ by the monotonicity of the code, and $\Cw{3+b}(\sigma')\in\{0,-1\}$ by the information monotonicity of the reference. If it is $-1$, so is $\zw{3+b}(\sigma')$. Otherwise the inner override leaves wire $3+b$ at $u_{3+b}(\sigma')$, which is not $+1$ by assumption, and $\zw{3+b}(\sigma')=\min_{j\leq 3+b}o(\Cw{j}(\sigma'),u_j(\sigma'))\leq u_{3+b}(\sigma')\leq 0$.
\end{proof}
At $b=0$ the corollary says that no loss of input makes such a composite read the $\VIOL$ threshold as cleared where the clean read had decided a hazard. The proof uses no order of $\bm C(\sigma')$, so it covers degraded codes outside the encoder's image. The guarantee holds for every one-sided filler, and every composite we report meets its hypothesis on every raw wire (\cref{grdtlgn:subsec:exp-composite}). What a one-sided learned filler adds is its accuracy on the undecided thresholds (\cref{grdtlgn:subsec:exp-composite}). A filler that reads both verdicts needs \cref{grdtlgn:prop:degradation} and with it an information-monotone learned part.

The same override around an LSTM would keep the wiring guarantee, which holds for any filler. It would carry neither \cref{grdtlgn:prop:degradation} nor the solver's checks, because an LSTM has no information order on its inputs and its continuous state does not make a finite-state circuit. We report the LSTM on its own as the accuracy baseline.

The composite is the monitor we propose to deploy. Its learned part holds $32$ trits. The exact online monitor, in the history form the solver encodes, holds the atom trits of the last $25$ ticks of the hazard specification of \cref{grdtlgn:sec:experiments}. These are $1{,}400$ trits for its seven atoms, and with a count of the ticks since the start the composite holds about $1{,}435$ trits in all. Laid out as one layered ternary circuit, the composite has $1{,}959$ gates, $1{,}087$ of them learned and $16$ of them override gates. It reads the monitor's eight trits as inputs, so the gates of the monitor's own realization come in addition, $3{,}440$ logic gates in the register realization of \cref{grdtlgn:sec:synthesis}. The standalone circuit of \cref{grdtlgn:sec:cell} holds $32$ trits in $1{,}591$ gates and carries no copy of the reference at run time. \cref{grdtlgn:subsec:exp-bmc} reports the certificates it holds.

\section{Training, Hardening and Certification}
\label{grdtlgn:sec:method}

Training produces a soft cell whose neurons are polynomials. Trajectory distillation hardens it into a ternary circuit whose every gate is one of the $19{,}683$ tables. Bounded model checking then treats the circuit and the exact online monitor as two finite-state machines and answers \cref{grdtlgn:def:tolerance} per bound and side. A satisfiable answer returns a trace. The composite of \cref{grdtlgn:sec:composite} places a learned circuit of the same kind behind the exact online monitor and inherits every one of these steps.

\subsection{Training Objective}
\label{grdtlgn:subsec:training}

The task loss is the mean squared error between the eight continuous output gates $u_0,\ldots,u_7$ and an eight-trit target. The AND chain is not in the training pass. A chain of minima passes gradient to the lowest gate of each prefix alone, so we train the soft network on the unchained gates. The chain is a fixed readout of seven AND gates, applied to the hardened circuit and at evaluation. We train the soft network against the code target, the thermometer code of the offline robustness $\rho$, computed on the complete run at the label deadband. Hardening (\cref{grdtlgn:subsec:distillation}) needs a target of its own, and two are legitimate. One is the same code target. The other is the soft target, the soft network's own eight outputs rounded to trits, which is the distillation target of the R-DTLGN paper. We harden the circuits we evaluate against the soft target. The offline labels supply every training signal, and the exact online monitor is never a training target. The objective adds the commitment term of \cref{grdtlgn:subsec:rdtlgn} with $\lambda_{\max}=0.5$ and a quadratic schedule. It also adds a numerical-monotonicity term that biases recurrent neurons toward the $172$ non-constant NM gates.

We use the exact online monitor's output as a training aid. It is never a target, and in the standalone circuit it is never a component. Its clamped estimate $\hat\rho=\mathrm{clamp}(0,L,U)$ satisfies $|\hat\rho|\leq|\rho|$ and never has the opposite sign, and on every threshold it has decided its value equals the code of $\rho$. The two-label loss uses that split, counted per threshold-tick, one threshold of the code at one tick. On a threshold-tick the monitor has decided, the squared error to the code is weighted by $W_d$. On a threshold-tick it has not decided and whose code value $c$ is nonzero, the plain squared error is joined by $W_s\,\mathrm{relu}(-c\,\hat y)^2$. This one-sided penalty against the wrong sign prices a $0$ below a wrong sign. Where the code is $0$ the loss is unchanged. We use $W_d=3$ and $W_s=8$. A wrong sign then costs $12$ wherever the code is nonzero, a $0$ costs $3$ where the monitor had decided and $1$ where it had not, and the true sign costs nothing. The loss changes what the soft network does where it is unsure. Its effect survives hardening when the hardening target keeps those zeros. The soft target keeps them, and the code target of a point estimate cannot.

The commitment term's breakpoints deserve a remark. The penalty $\min\{(x+1)^2,\,x^2,\,(x-1)^2\}$ has its breakpoints at $\pm\tfrac12$. On the clipped range $0$ therefore owns a basin of width $1$ and each of $\pm 1$ a basin of width $\tfrac12$, and the matching rounding rule places its boundaries at $\pm\tfrac12$. Nothing in a ternary code justifies that asymmetry. On the output code a $0$ leaves open one threshold's question, and inside a gate's table $0$ is one of three values. Weighting the middle term by $4$ moves the breakpoints to $\pm\tfrac13$ and gives the three basins equal width. It is the rule for every network in this paper, in the penalty, in the warm start, and in the rounding of the soft target.

\subsection{Hardening by Trajectory Distillation}
\label{grdtlgn:subsec:distillation}

Rounding each neuron to its nearest table is the warm start and never the result. In recurrence each rounding error re-enters the cell at the next tick and compounds over the unroll. The rounded warm start of A3 (\cref{grdtlgn:subsec:setup}) reads $\UNK$ on most ticks, and that of the gated aircraft circuit of seed 28 (\cref{grdtlgn:sec:testbed}) reads $\VIOL$ on every tick. We harden by the greedy coordinate descent of \citet{damera2026stabilityrealizabilityrecurrentpolynomial} on a calibration set of $128$ runs. A sweep visits every learned gate in output-to-input order and replaces it by the non-constant NM gate that most lowers the objective. The objective is the count of chained output trits that differ from the target over all scored ticks. One detail is new. The objective counts after the AND chain, on the same eight values the certificate reads. Counting before the chain charges a single low gate turned to $-1$ once per tick, while the chain carries it into every higher trit. Where no candidate lowers the count, the gate keeps its table. Sweeps repeat until one makes no swap, and we call that stop hardened. A second phase then replaces gates by NM$\,\cap\,$IM candidates within a tolerance. A table outside the NM vocabulary therefore stays wherever no candidate beats it, and at the stop most tables are still the warm start's. Of the $1{,}087$ learned tables, $427$ differ from the warm start in A3 and $266$ in the aircraft circuit. Of the same tables, $461$ and $321$ are among the $172$ non-constant NM tables. Of A3's learned gates $33.7\%$ end in NM$\,\cap\,$IM, and of the aircraft circuit's $27.5\%$. The guarantees of \cref{grdtlgn:subsec:rdtlgn} hold by architecture when every gate on a path to an output is IM. Hardening inside the IM vocabulary is a separate procedure (\cref{grdtlgn:app:im}).

\subsection{Bounded Model Checking}
\label{grdtlgn:subsec:bmc}

After distillation the monitor is a deterministic finite-state machine with input alphabet $\Tset^{8A+B}$, state $\Tset^S$, and output $\Tset^8$. We encode each trit as a Boolean pair $(s,m)$, sign and non-zero flag, with the invalid code excluded. Each hardened gate becomes a nine-case if-then-else over its two parent trits, and the multiplexer a fixed table. We encode the exact online monitor's realization the same way. We unroll both machines from tick $0$ to a horizon $T$, the circuit from $\bot$ and the reference reading every tick before tick $0$ as $\mathrm{TRUE}$ (\cref{grdtlgn:def:tolerance}). Both read one shared input trace, constrained to the encoder's image and to the input model's relations. The formula grows linearly in $T$.

We ask one query per bound and side. The $\SAT$-side query at bound $b$ asserts the existence of a tick $k<T$ at which \cref{grdtlgn:eq:sat-side} holds; the $\VIOL$-side query asserts \cref{grdtlgn:eq:viol-side}. UNSAT certifies the bound up to $T$. SAT returns an input trace, which we replay in an independent evaluator of both machines before it counts. Every counterexample in this paper is inside the encoder's image and agrees with the solver's model on every trit. Beside every UNSAT we run the reachability query ``the compared trit takes the forbidden value on some admissible trace'' and the decisiveness measurement of \cref{grdtlgn:prop:vacuity} on the corpus. Together they tell an earned certificate from a vacuous one.

The horizon matters for what the certificate means. An UNSAT up to $T$ is a base case for the ticks before $T$. We extend it by $k$-induction on the product machine~\citep{sheeran2000checking}. The step asks whether a contradiction can follow $k$ conforming ticks from an arbitrary circuit state and an arbitrary admissible input history. The exact online monitor needs no state of its own in the step. Its read at tick $t$ touches the atoms at ticks $t-25$ to $t$, so the product state is the circuit's $S$ state trits together with $26$ ticks of input history inside the input model. If the step is UNSAT, the base case extends to every horizon. A step from an arbitrary state also admits circuit states that no run reaches. A closed set of circuit states narrows it. It is a set proved to contain the start state and to be kept by every admissible tick, so it contains every reachable state. We then ask the step from every state of that set.

The step must also cover the ticks at which the reference still reads padded history. A history position before tick $0$ reads $\mathrm{TRUE}$ (\cref{grdtlgn:def:tolerance}). The step therefore lets the history begin with a block of such positions, followed by a first real tick that obeys the input model's first-tick rule where the input model has one. On the parkour corpus the base case covers ticks $0$ to $19$. The step at $k=1$ admits up to six positions before tick $0$, which covers every first contradiction at tick $20$ to $25$ as well as every later one. On the aircraft testbed the base case covers ticks $0$ to $14$. For the every-horizon certificate there we run the step at depth $0$, a single tick from any state of the closed set. We run it once for each count $0$ to $25$ of positions before tick $0$, which covers every tick from the first with no base case. A step at depth $0$ that is unsatisfiable with every state trit free says more than induction needs, since the property then holds at each tick from every circuit state, reachable or not. On the parkour corpus that step admits up to five positions before tick $0$, so it covers every tick from $20$ on. The $20$-tick bounded query with a fresh free state entering every tick after the first covers ticks $1$ to $19$, and at tick $0$ the circuit starts from $\bot$.

\section{Experiments on Quadruped Parkour}
\label{grdtlgn:sec:experiments}

The experiments answer four questions. \textbf{RQ1.} How accurate and how decisive is each monitor against the offline robustness, beside the exact online monitor alone, an LSTM on its native real-valued inputs, and a binary recurrent logic gate network? \textbf{RQ2.} What does the composite's construction guarantee on the hardened artifact, and what does its learned part add where the monitor is silent? \textbf{RQ3.} Which certificates do the standalone circuits hold, at which bounds, over which input sequences and at which horizons, and how decisive are the certified circuits? \textbf{RQ4.} What does the third value do when the input is lost or perturbed, and when every gate is information monotone? \cref{grdtlgn:sec:testbed} repeats RQ1 and RQ3 on a second system.

\subsection{Setup}
\label{grdtlgn:subsec:setup}

\noindent\textbf{Corpus.} Runs come from a Boston Dynamics Spot on a procedurally generated parkour course in Isaac Lab on the Newton physics engine~\citep{mittal2025isaac}. The engine uses soft contacts with a contact margin, so a nonzero contact force is not by itself a collision. A teacher policy trained with PPO on a terrain curriculum of rising difficulty is distilled into a student that acts from depth and proprioception~\citep{cheng2024extreme,hoeller2024anymal}. This paper uses the runs of four training checkpoints of the teacher. The simulator records at $50\,\mathrm{Hz}$ and the monitor reads at $25\,\mathrm{Hz}$, so a tick is $0.04\,\mathrm{s}$. Runs last at most $750$ ticks and $562$ recorded ticks on average. Every network is trained on the training split, $10{,}011$ runs. Step selection reads $192$ runs of the validation split. Every held-out number below is on that split, $2{,}015$ runs with $1{,}116{,}000$ scored ticks. The scored ticks of a run are its recorded ticks from tick $8$, the first tick at which every atom of the specification is available, to its last recorded tick. A third split is reserved and was read by no training run, query or measurement in this paper. Distillation uses a calibration set of $128$ runs of the training split, evenly spaced by index. Labels are the offline robustness of the specification on the complete run, ternarized at $\delta_{\mathrm{spec}}=3/17$ and thermometer-coded as in \cref{grdtlgn:subsec:output-code}.

\noindent\textbf{Specification.} The monitor checks a platform-hazard specification designed for this corpus,
\begin{equation}
H_{[0,25]}\Big(N \wedge \big(T \vee \lozenge_{[0,26]}\square_{[0,5]}(Y\wedge T\wedge P)\big) \wedge \lozenge_{[0,20]} X \wedge (S_u\vee L_g)\Big).
\label{grdtlgn:eq:hazard}
\end{equation}
Each atom compares one channel with a fixed bar. $N$ holds when the peak contact force on the trunk and the sensor mount is at most $196\,\mathrm{N}$, and $L_g$ when that on every body other than the feet is at most $416\,\mathrm{N}$. $T$ holds when the trunk's tilt from vertical is at most $6.7^\circ$, $P$ when its nose-down pitch is at most $11.3^\circ$, and $Y$ when the magnitude of its yaw acceleration is at most $5.9\,\mathrm{rad/s^2}$. $S_u$ holds when at least three of the four feet were usable, in contact and at the terrain surface, within the last $19$ samples. $X$ holds when some joint's torque, reconstructed from the joint controller's law, exceeded its ceiling on at most $64\%$ of the last $40$ ticks. In words, over the last second the trunk was not struck, the body was level or settled level within about a second, the actuators left their limits within $0.8\,\mathrm{s}$, and the robot was supported or free of large body contact. $N$, $L_g$ and $S_u$ use the simulator's contact forces and terrain geometry. A trit-tick is one code trit at one scored tick. We required the specification to leave at least $45\%$ of its trit-ticks undecided for the exact online monitor, so that a learned monitor has something to predict. We also required it to reach $\rho<0$ on some scored tick of at least $90\%$ of the runs in which the trunk or sensor mount has a nonzero contact force. On the validation split it leaves $53.2\%$ of the trit-ticks undecided and meets the second requirement on all $236$ such runs. Its label is violated on $74.0\%$ of the scored ticks, unknown on $6.6\%$ and satisfied on $19.4\%$. The exact online monitor decides the verdict, $\SAT$ or $\VIOL$, on $30.7\%$ of the scored ticks. We call these $342{,}822$ ticks decided and the other $773{,}178$ open.

\noindent\textbf{Circuits.} Every learned circuit has $32$ state trits and $20$ learned layers, for $1{,}087$ learned gates. The circuits also read $30$ side channels, the other observables computed from the same telemetry (contact, joint, terrain and progress quantities), each ternarized once about its training median. The packed circuit, the hardened cell and its AND chain laid out as one layered ternary circuit of $27$ layers, has $1{,}591$ gates. Soft networks train for $5{,}000$ steps at batch $32$ with a learning rate decaying from $3\times 10^{-4}$ to $3\times 10^{-5}$ and the equal-cell commitment penalty, and we round them at $\pm\tfrac13$ for the warm start. Distillation runs to its own stop, at most $20$ sweeps, and we call a circuit hardened when its sweep stopped on its own. The GR-DTLGN circuits come from one recipe, the two-label loss of \cref{grdtlgn:subsec:training} and the soft target rounded at $\pm\tfrac13$. They form three batches. A0 to A3 are four seeds. B0 to B31 are $32$ further seeds, hardened in order of their soft networks' validation error. C holds the seeds $32$ to $63$ of the same recipe (\cref{grdtlgn:app:batch}). Every circuit we evaluate is hardened against the soft target (\cref{grdtlgn:subsec:training}). A prime marks a circuit re-hardened from the same warm start against the chained target, the soft target put through the AND chain. The composite fills the exact online monitor's undecided thresholds with a GR-DTLGN trained for the override and hardened against its own soft target, four seeds.

\noindent\textbf{Baselines.} The first baseline is an LSTM regressing $\rho$ from the seven real-valued atom margins, its native input. It has hidden size $94$ ($38{,}447$ parameters) and peak learning rate $0.003$, with $8$ seeds stopped by validation patience. We read its estimate of $\rho$ through the same eight-trit thermometer code as the circuits' output. It reads $\SAT$ where the estimate exceeds $3/17$, $\VIOL$ where it lies below $-3/17$, and abstains in between. The second baseline is a binary recurrent logic gate network of the same cell shape and wiring, a softmax over the $16$ two-input binary gates per neuron hardened by the same sweep, $4$ seeds. \cref{grdtlgn:app:repro} gives the layer widths, the training and distillation settings, the solver's limits, the hardware and the run times.

\subsection{Accuracy and Coverage (RQ1)}
\label{grdtlgn:subsec:exp-accuracy}

\begin{figure*}[t]
  \centering
  \begin{tikzpicture}[x=1in,y=1in]
    \node[anchor=north west,inner sep=0] at (0,0) {\includegraphics[width=6.5in,trim=0 0 0 1.3in,clip]{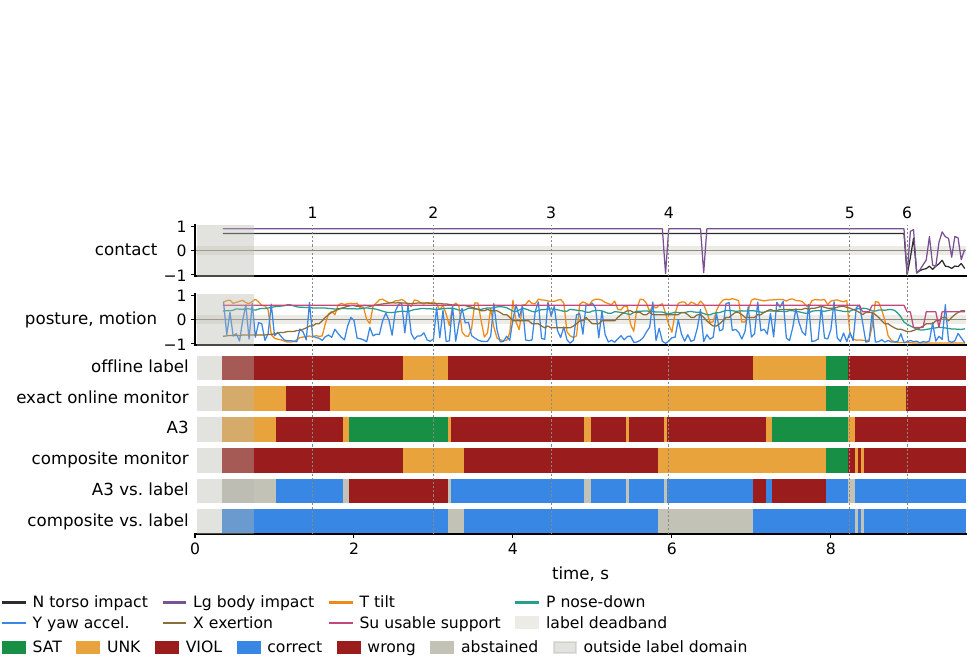}};
    \node[anchor=south,inner sep=0] (s1) at (0.7115in,0.14in) {\includegraphics[width=1.027in]{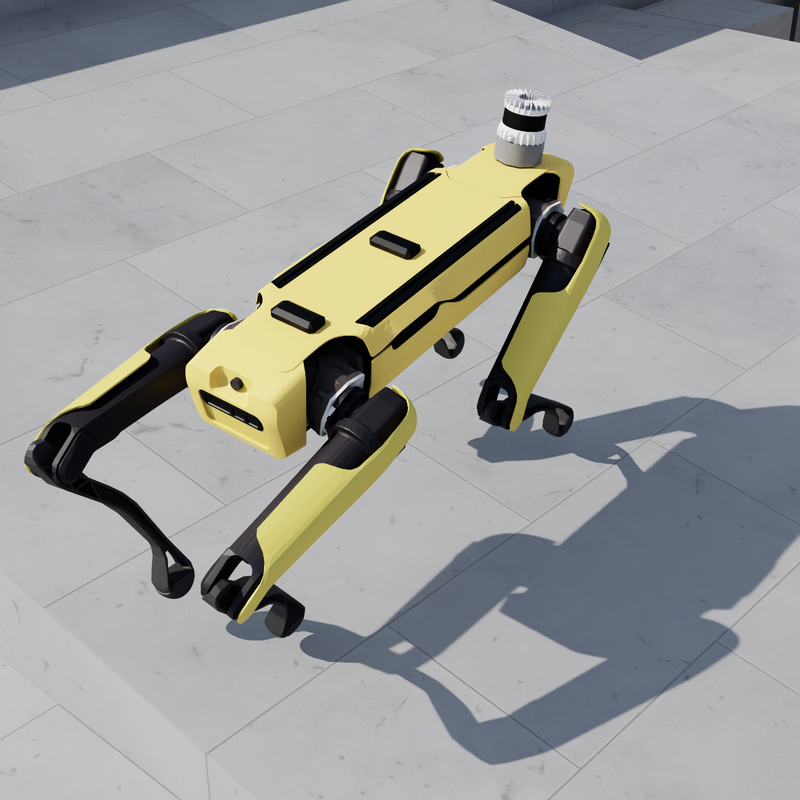}};
    \node[anchor=north west,fill=black!80,text=white,font=\fontsize{7}{8}\selectfont,inner sep=1.5pt] at (s1.north west) {1};
    \node[anchor=south,inner sep=0] (s2) at (1.7665in,0.14in) {\includegraphics[width=1.027in]{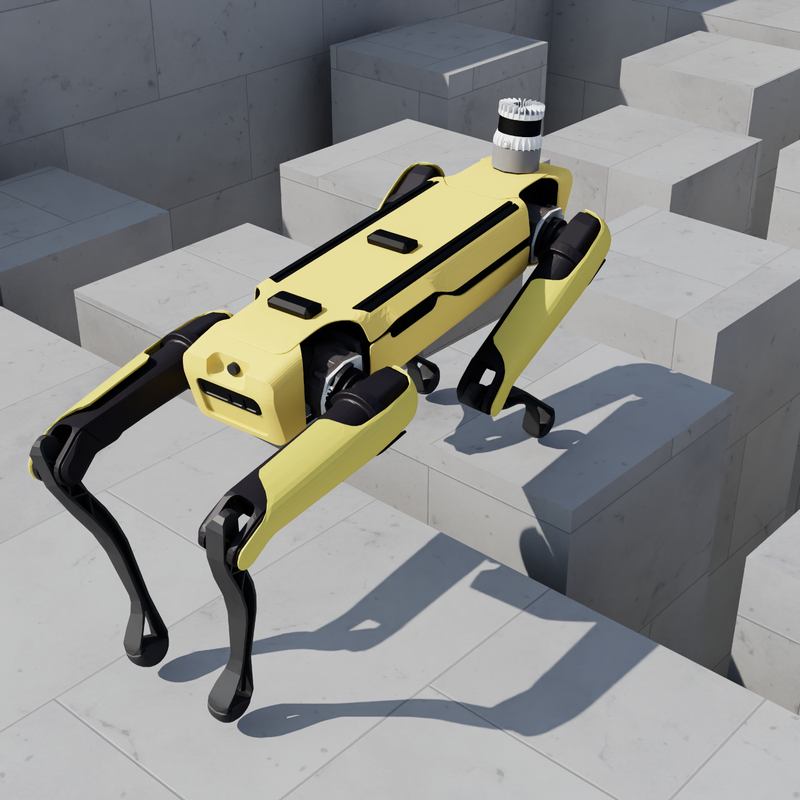}};
    \node[anchor=north west,fill=black!80,text=white,font=\fontsize{7}{8}\selectfont,inner sep=1.5pt] at (s2.north west) {2};
    \node[anchor=south,inner sep=0] (s3) at (2.8215in,0.14in) {\includegraphics[width=1.027in]{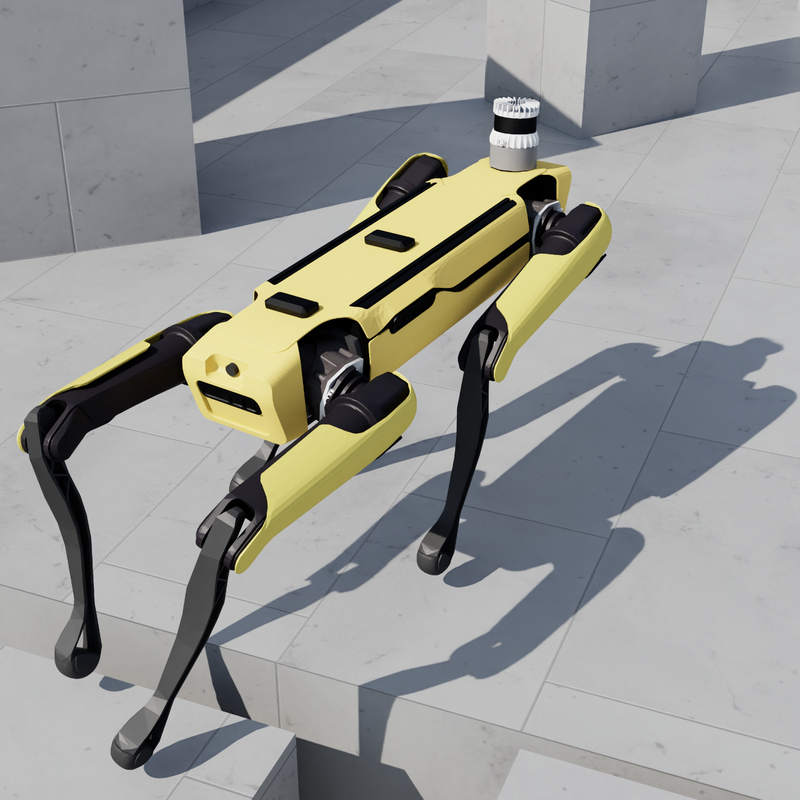}};
    \node[anchor=north west,fill=black!80,text=white,font=\fontsize{7}{8}\selectfont,inner sep=1.5pt] at (s3.north west) {3};
    \node[anchor=south,inner sep=0] (s4) at (3.8765in,0.14in) {\includegraphics[width=1.027in]{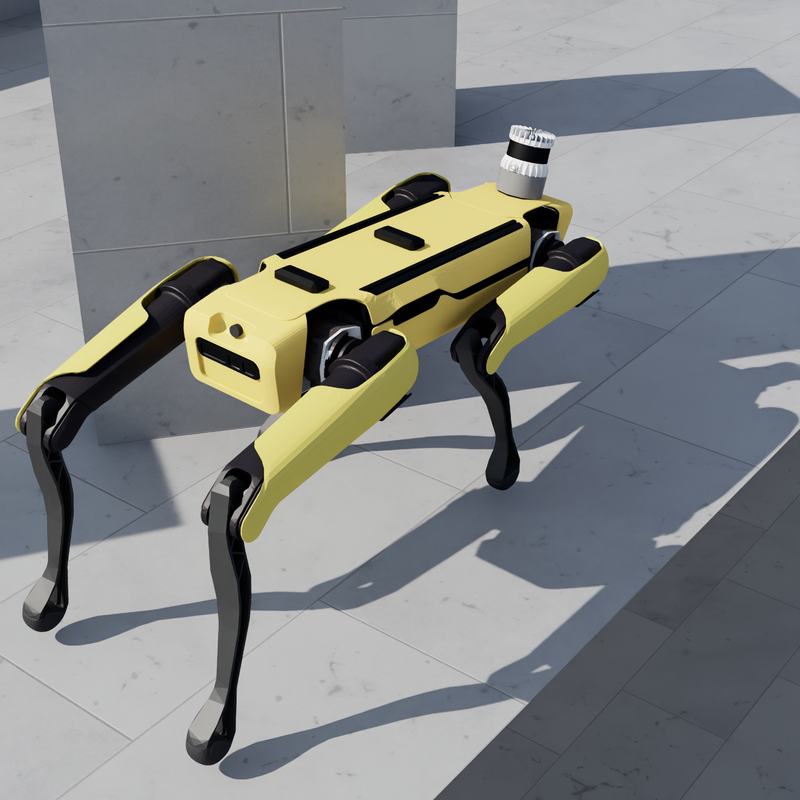}};
    \node[anchor=north west,fill=black!80,text=white,font=\fontsize{7}{8}\selectfont,inner sep=1.5pt] at (s4.north west) {4};
    \node[anchor=south,inner sep=0] (s5) at (4.9315in,0.14in) {\includegraphics[width=1.027in]{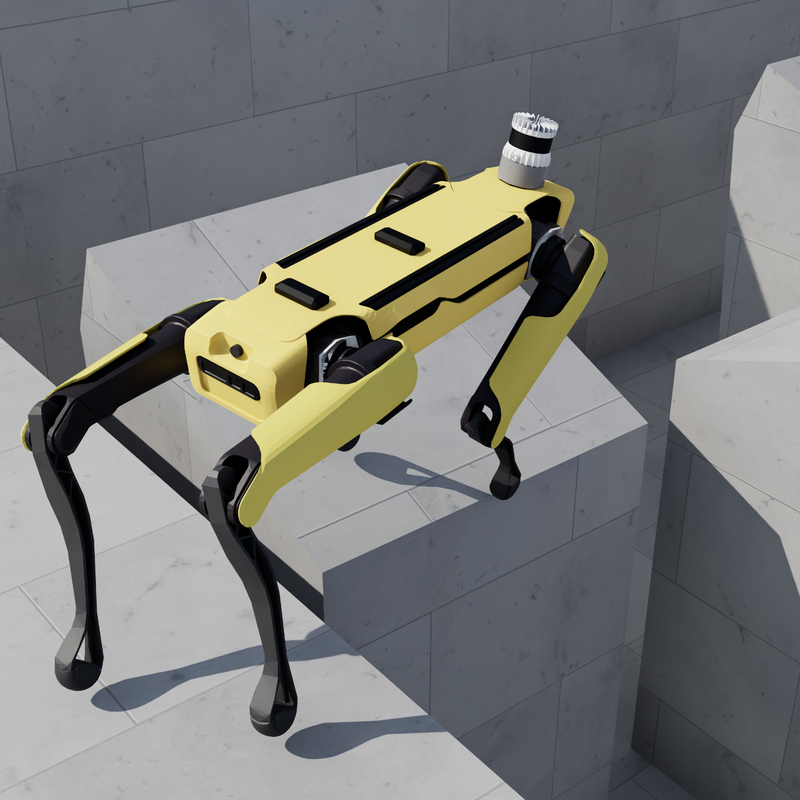}};
    \node[anchor=north west,fill=black!80,text=white,font=\fontsize{7}{8}\selectfont,inner sep=1.5pt] at (s5.north west) {5};
    \node[anchor=south,inner sep=0] (s6) at (5.9865in,0.14in) {\includegraphics[width=1.027in]{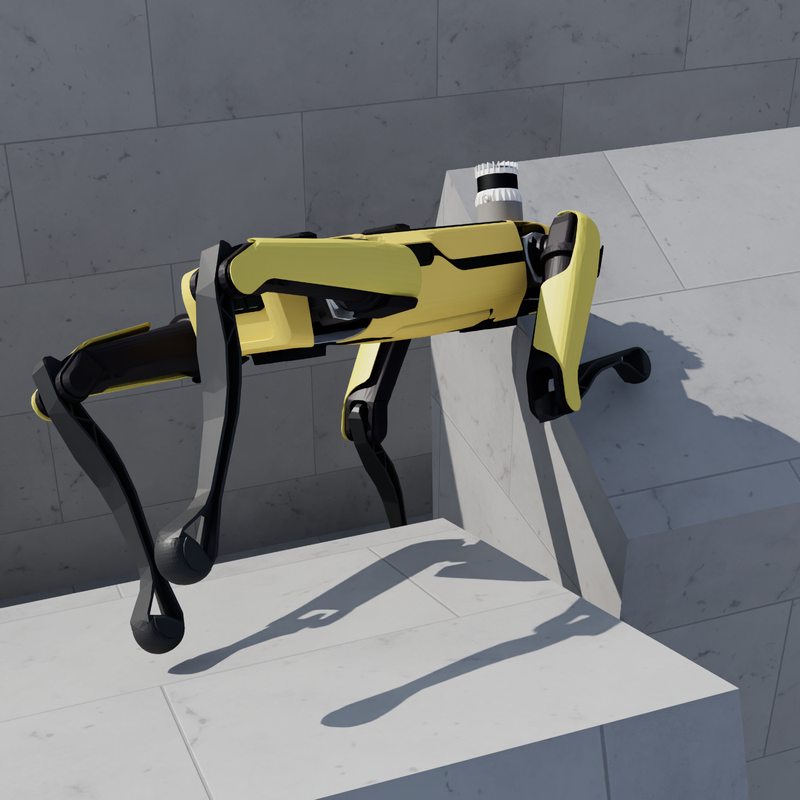}};
    \node[anchor=north west,fill=black!80,text=white,font=\fontsize{7}{8}\selectfont,inner sep=1.5pt] at (s6.north west) {6};
    \foreach \c/\x in {0.7115/2.0842,1.7665/2.8897,2.8215/3.6739,3.8765/4.4582,4.9315/5.6664,5.9865/6.0479} {\draw[black!60,line width=0.4pt] (\c,0.14) -- (\x,0);}
  \end{tikzpicture}
  \caption{A held-out run in which the trunk is struck, read against the hazard specification $H_{[0,25]}\big(N \wedge (T \vee \lozenge_{[0,26]}\square_{[0,5]}(Y\wedge T\wedge P)) \wedge \lozenge_{[0,20]} X \wedge (S_u\vee L_g)\big)$. Rows: simulator snapshots at the six marked instants (the near wall of the lane is cut away; at 5 the label turns $\VIOL$, at 6 the trunk is struck), the atoms with the label deadband, the offline label, the exact online monitor, A3, the composite monitor, and the agreement of A3 and of the composite with the label. Light grey covers the ticks outside the corpus's label domain, the first $18$ recorded ticks of the run, which the corpus leaves out as warm-up. Scoring starts at recorded tick $8$ (\cref{grdtlgn:subsec:setup}), so the first ten scored ticks lie under the grey. Of the $236$ held-out runs with a trunk contact, $13$ meet three conditions. The label and A3 read $\VIOL$ at the peak contact inside the label domain, the label is not $\VIOL$ for at least $0.4\,\mathrm{s}$ just before the violated stretch that holds the peak, and A3 equals the exact monitor wherever it decides. This run has the largest peak contact force among them.}
  \label{grdtlgn:fig:parkour-strike}
\end{figure*}

\begin{figure*}[t]
  \centering
  \begin{tikzpicture}[x=1in,y=1in]
    \node[anchor=north west,inner sep=0] at (0,0) {\includegraphics[width=6.5in,trim=0 0 0 1.3in,clip]{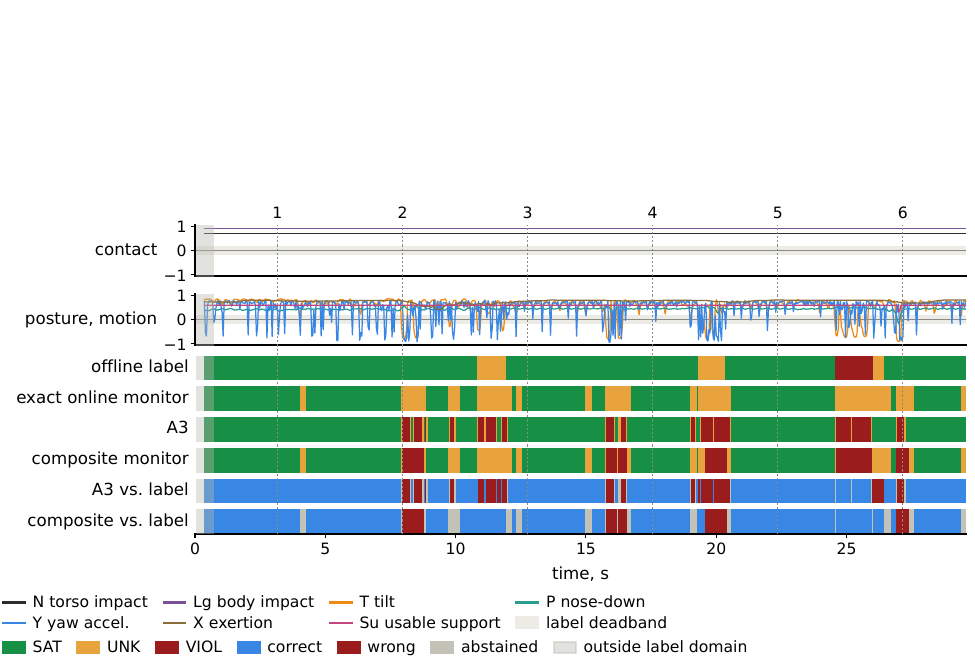}};
    \node[anchor=south,inner sep=0] (s1) at (0.7115in,0.14in) {\includegraphics[width=1.027in]{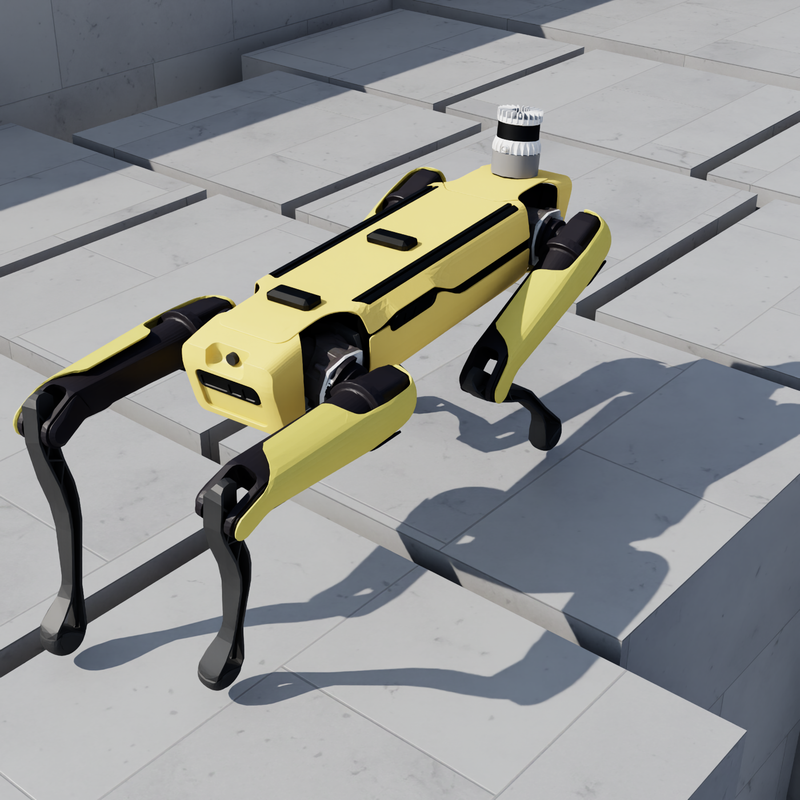}};
    \node[anchor=north west,fill=black!80,text=white,font=\fontsize{7}{8}\selectfont,inner sep=1.5pt] at (s1.north west) {1};
    \node[anchor=south,inner sep=0] (s2) at (1.7665in,0.14in) {\includegraphics[width=1.027in]{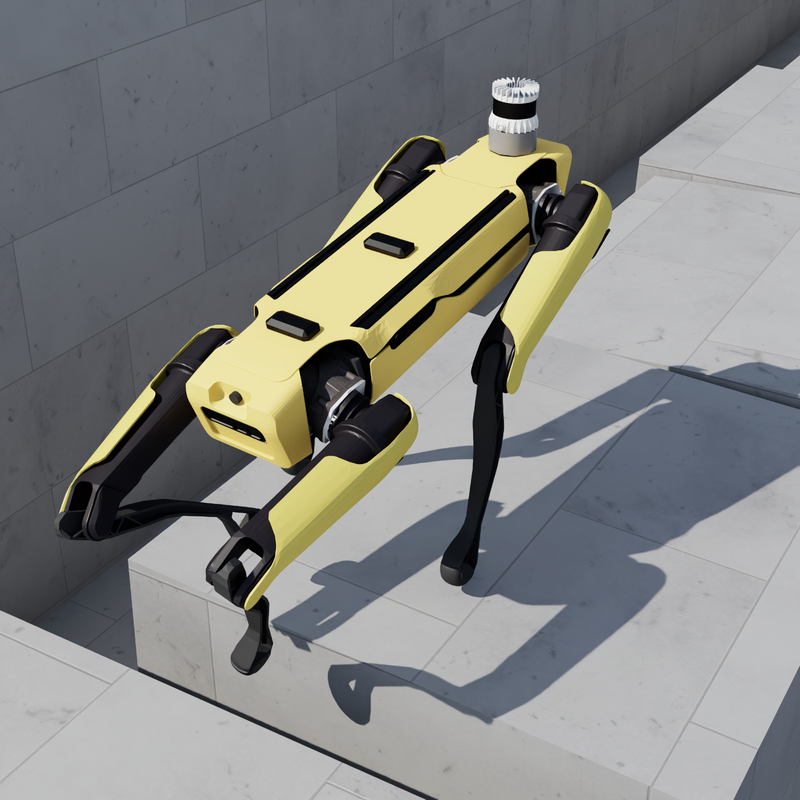}};
    \node[anchor=north west,fill=black!80,text=white,font=\fontsize{7}{8}\selectfont,inner sep=1.5pt] at (s2.north west) {2};
    \node[anchor=south,inner sep=0] (s3) at (2.8215in,0.14in) {\includegraphics[width=1.027in]{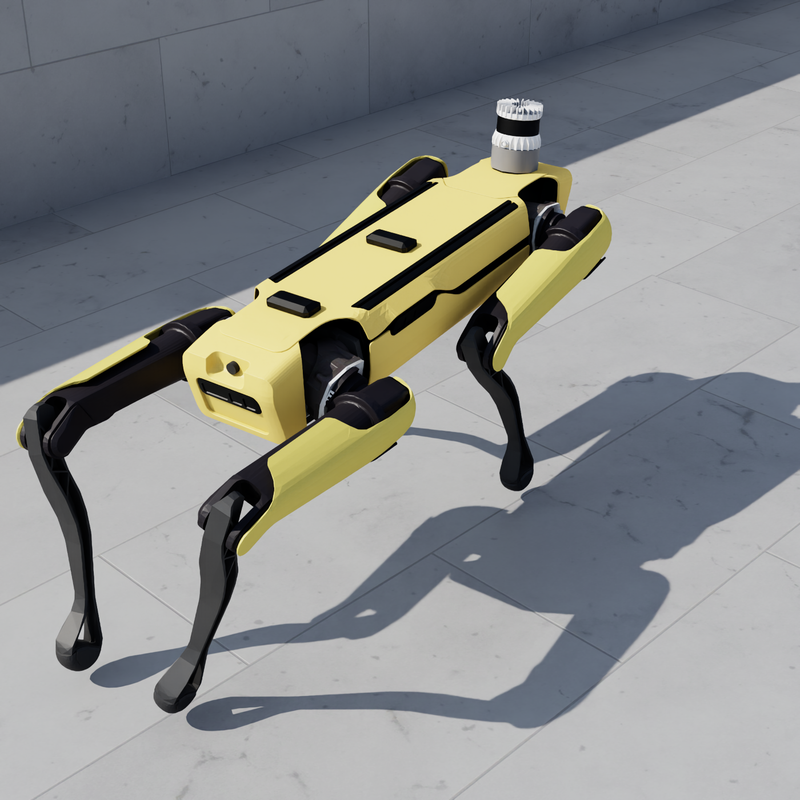}};
    \node[anchor=north west,fill=black!80,text=white,font=\fontsize{7}{8}\selectfont,inner sep=1.5pt] at (s3.north west) {3};
    \node[anchor=south,inner sep=0] (s4) at (3.8765in,0.14in) {\includegraphics[width=1.027in]{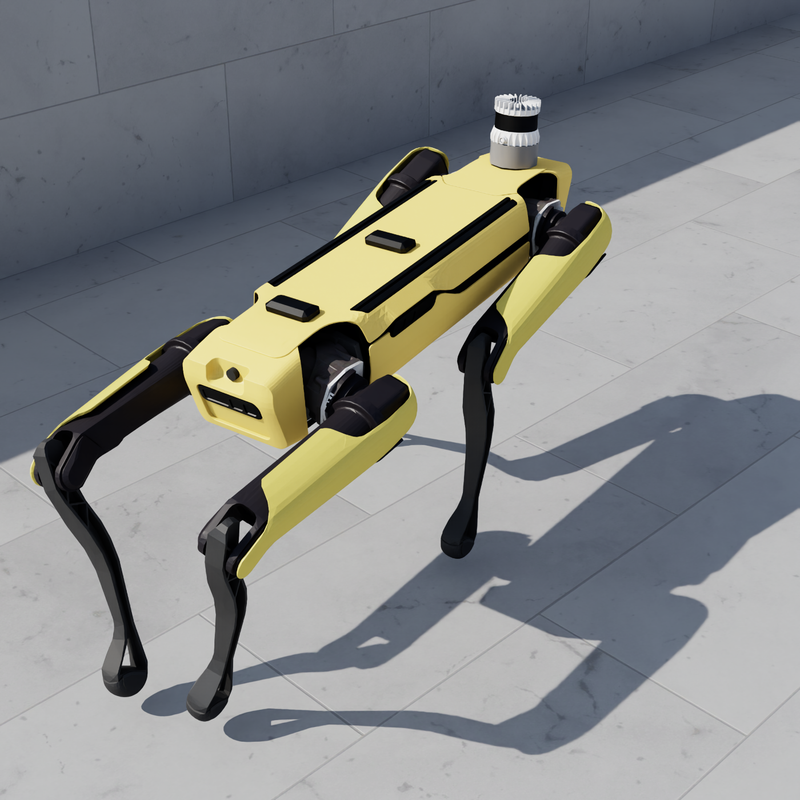}};
    \node[anchor=north west,fill=black!80,text=white,font=\fontsize{7}{8}\selectfont,inner sep=1.5pt] at (s4.north west) {4};
    \node[anchor=south,inner sep=0] (s5) at (4.9315in,0.14in) {\includegraphics[width=1.027in]{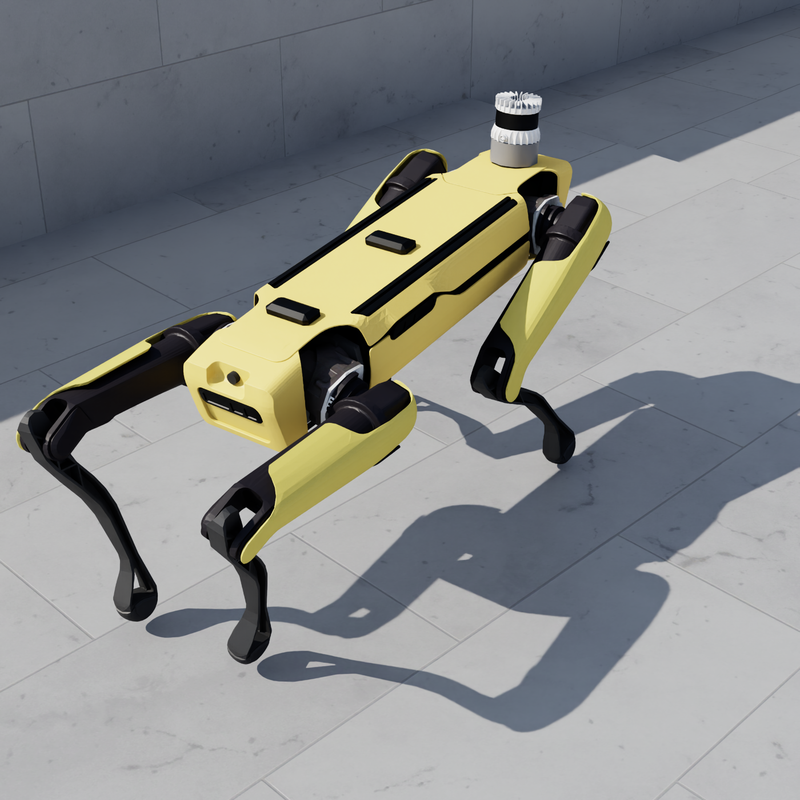}};
    \node[anchor=north west,fill=black!80,text=white,font=\fontsize{7}{8}\selectfont,inner sep=1.5pt] at (s5.north west) {5};
    \node[anchor=south,inner sep=0] (s6) at (5.9865in,0.14in) {\includegraphics[width=1.027in]{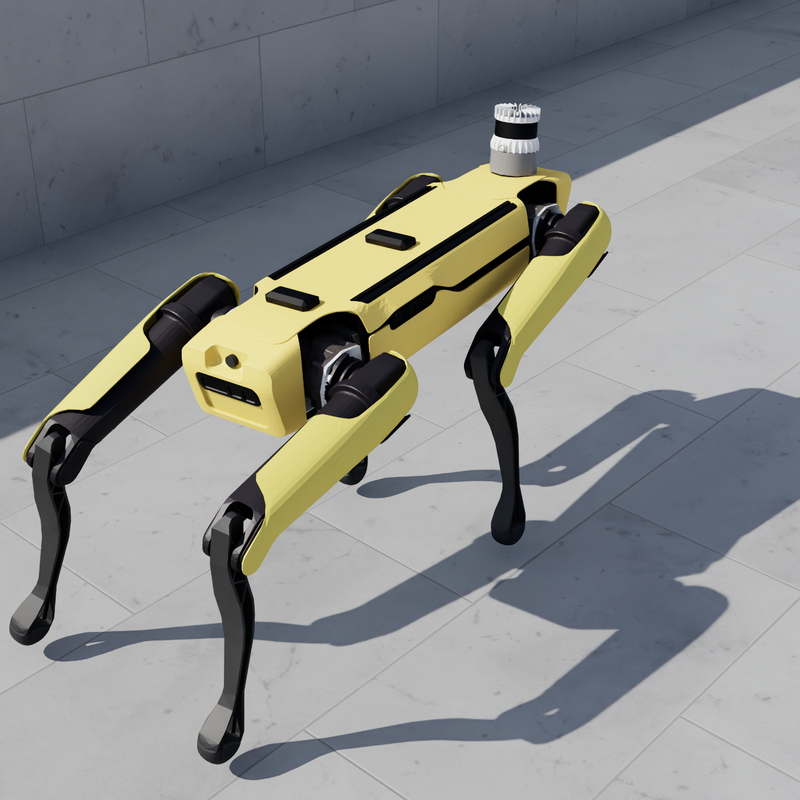}};
    \node[anchor=north west,fill=black!80,text=white,font=\fontsize{7}{8}\selectfont,inner sep=1.5pt] at (s6.north west) {6};
    \foreach \c/\x in {0.7115/1.8491,1.7665/2.6832,2.8215/3.5173,3.8765/4.3513,4.9315/5.1854,5.9865/6.0195} {\draw[black!60,line width=0.4pt] (\c,0.14) -- (\x,0);}
  \end{tikzpicture}
  \caption{A held-out run without a trunk contact, with the rows of \cref{grdtlgn:fig:parkour-strike}. It is the strike-free run with the smallest share of violated label ticks ($0.05$) on which A3 never contradicts a decided verdict of the exact monitor. The specification is violated on $74\,\%$ of all scored ticks of this policy.}
  \label{grdtlgn:fig:parkour-clean}
\end{figure*}

\begin{table}[t]
  \centering\footnotesize\setlength{\tabcolsep}{4pt}
  \caption{The hazard specification~\eqref{grdtlgn:eq:hazard} on the validation split, every circuit read after the AND chain, medians over seeds where stated. Acc. is the share of scored ticks on which the verdict equals the offline label. Committed is the share of the exact online monitor's decided ticks on which the circuit reads a verdict. Opp. is the share of decided ticks that contradict \cref{grdtlgn:def:tolerance} at bound $1$ (the opposite verdict) and at bound $0$, on either side.}
  \label{grdtlgn:tab:accuracy}
  \begin{tabular}{lccccccc}
    \toprule
    Monitor & Acc. & Bal. acc. & Kappa & Recall V / U / S & Committed & Opp., $b=1$ & Opp., $b=0$ \\
    \midrule
    Constant $\VIOL$ & 0.740 & 0.333 & 0 & 1.00 / 0.00 / 0.00 & 1 & 0.477 & 0.477 \\
    Exact monitor alone & 0.373 & 0.658 & 0.223 & 0.22 / 1.00 / 0.76 & 1 & 0 & 0 \\
    LSTM (8 seeds) & 0.922 & 0.793 & 0.807 & 0.98 / 0.57 / 0.84 & 0.983 & 0.0003 & 0.0035 \\
    Composite (4 seeds) & 0.858 & 0.799 & 0.679 & 0.89 / 0.75 / 0.76 & 1 & 0 & 0 \\
    A0 & 0.820 & 0.588 & 0.573 & 0.88 / 0.03 / 0.86 & 0.997 & 0.037 & 0.037 \\
    A1 & 0.707 & 0.646 & 0.453 & 0.72 / 0.48 / 0.74 & 0.891 & 0.018 & 0.019 \\
    A2 & 0.793 & 0.578 & 0.533 & 0.84 / 0.02 / 0.88 & 0.997 & 0.036 & 0.036 \\
    A3 & 0.772 & 0.580 & 0.500 & 0.82 / 0.11 / 0.81 & 0.967 & 0.044 & 0.053 \\
    \bottomrule
  \end{tabular}
\end{table}

\cref{grdtlgn:tab:accuracy} reports every monitor against the offline label. The constant $\VIOL$ label scores balanced accuracy $1/3$ and accuracy $0.740$. The exact online monitor alone reaches balanced accuracy $0.658$, because every tick labelled $\UNK$ lies among the ticks it leaves open, where it gives no verdict. Its accuracy is $0.373$ and its kappa $0.223$. The LSTM reaches balanced accuracy $0.793$ (eight seeds, $0.789$ to $0.798$), kappa $0.807$ and accuracy $0.922$. It commits on $98.3\%$ of the decided ticks and gives the opposite verdict on $0.03\%$ of them. The composite reaches balanced accuracy $0.799$, kappa $0.679$ and accuracy $0.858$, and by construction it gives no opposite verdict on a decided tick. The four standalone circuits A0 to A3 reach balanced accuracy $0.578$ to $0.646$. The binary recurrent baseline, which has no third value, reaches $0.550$ (four seeds, $0.430$ to $0.576$). Its verdict-pair trits take the sign opposite to the monitor's decided trits on $11.0\%$ of them. Per training checkpoint the composite and the LSTM stay within $0.015$ of each other in balanced accuracy (\cref{grdtlgn:app:checkpoints}).

\cref{grdtlgn:fig:parkour-strike,grdtlgn:fig:parkour-clean} show two held-out runs read by A3 and by the composite. On the $234$ scored ticks of the run with a trunk strike, A3 is right on $156$, wrong on $52$ and abstains on $26$. The composite is right on $197$, wrong on $0$ and abstains on $37$. On the $731$ scored ticks of the run without a trunk contact, A3 is right on $599$, wrong on $107$ and abstains on $25$. The composite is right on $583$, wrong on $73$ and abstains on $75$.

The decided and the open ticks separate what the monitors do. On the decided ticks the exact online monitor alone is exact, because a decided verdict equals the label by information monotonicity. On the open ticks the monitor gives no verdict at all, so whatever a learned monitor adds is there. The nine standalone circuits that RQ3 certifies on the $\SAT$ side commit on $72$ to $100\%$ of the $773{,}178$ open ticks.

As an early warning, the composite, B12 and the LSTM raise a correct $\VIOL$ before the exact monitor on $81$ to $82\%$ of the $2{,}014$ runs whose label is violated somewhere. A run counts when its first $\VIOL$ verdict is correct and comes before the exact monitor's first decided $\VIOL$. On $303$ of those runs the exact monitor decides no $\VIOL$ within the scored ticks, and a correct first $\VIOL$ there counts as earlier with no lead to measure. The lead over the exact monitor is measured on the runs on which the exact monitor decides a $\VIOL$ and the first $\VIOL$ is correct. These are $1{,}529$ runs for the composite, $1{,}556$ for B12 and $1{,}544$ for the LSTM, medians over seeds for the composite and the LSTM. The median lead is $0.8\,\mathrm{s}$ for the composite and the LSTM and $0.76\,\mathrm{s}$ for B12. The first $\VIOL$ of the composite, B12 and the LSTM comes before the label's first $\VIOL$ on $19.0$, $15.9$ and $17.4\%$ of the $2{,}014$ runs, against $38.0\%$ for the constant $\VIOL$ label. On the $765$ of those runs whose violation begins after the first tick, the three lead by a median of $3.7$ to $3.8\,\mathrm{s}$ where their first $\VIOL$ is right, measured on $295$, $326$ and $310$ runs.

\subsection{Composite Monitor (RQ2)}
\label{grdtlgn:subsec:exp-composite}

\noindent\textbf{Solver checks.} The composite meets all four clauses of \cref{grdtlgn:def:tolerance} at every bound by construction for every input. The solver confirms the construction on the hardened artifact of each of the four seeds. The one-step wiring check, the bound-$0$ base case at $20$ ticks and the inductive step are unsatisfiable on the $\SAT$ side and on the $\VIOL$ side. As a control, a deliberately miswired copy returns a replayed witness. These queries ran under the envelope input model of \cref{grdtlgn:app:envelope}.

\noindent\textbf{What the learned part adds.} On the $773{,}178$ open ticks the composite commits to a verdict on $77.8\%$, and its verdict equals the offline label on $79.5\%$. It commits to the verdict opposite to the label's on $3.1\%$ of the same ticks. Each share is the median of four seeds. Its gain of $0.14$ in balanced accuracy over the monitor comes from the learned part's $\VIOL$ commitments on the open ticks, and its $\SAT$ verdicts are the monitor's own. Across the four seeds the composite reads balanced accuracy $0.792$ to $0.800$.

\noindent\textbf{An information-monotone learned part.} The same wiring carries the ungated circuit hardened in the IM vocabulary of RQ4, every gate of which is in the class. With it the composite reads balanced accuracy $0.779$, $0.12$ above the monitor alone. On the monitor's undecided verdict-pair trits it gives the wrong sign on $0.8\%$, against $4.0\%$ for the unrestricted composite. It passes the same solver checks.

\noindent\textbf{Loss of input.} \cref{grdtlgn:cor:one-sided} covers every composite we report. For each of the five learned parts, the four seeds of the gated composite and the information-monotone one, the solver shows that no raw output wire can emit $+1$, from any state and with any input. Each of the $40$ one-tick queries, one per learned part and wire, is unsatisfiable. The corollary therefore holds for all five composites at every bound from $0$ to $4$ and at every horizon, and the gated learned parts need no information monotonicity for it. No loss of input, whether erased trits, codes outside the encoder's image or whole atoms blanked, makes any of these composites clear a $\VIOL$ threshold where the clean read had decided a hazard. The two-copy query from the first tick agrees. It runs over $20$ ticks under the envelope input model, with the degraded trace free below the clean one. A clean $-1$ of the exact online monitor on wire $3+b$ beside a degraded composite reading $+1$ there is unsatisfiable for all five composites at every bound from $0$ to $4$. This event contains the one the corollary excludes, and the answer holds for erasures of any trits and of whole atoms. For each bound and each erasure model, the solver also returns a replayed witness that the premise is reachable. The witness is a clean admissible trace on which the exact online monitor reads $-1$ on the compared wire, with a degraded copy on which it reads $0$ there.

\noindent\textbf{Loss of input, both sides.} With an information-monotone learned part, \cref{grdtlgn:prop:degradation} also bounds the $\SAT$ side. We fill the composite with a second ungated circuit hardened in the IM vocabulary, all $1{,}055$ of whose learned tables are information monotone, with the all-unknown start state. Its eight raw output wires emit no $+1$ from any state with any input, so this composite holds the $\VIOL$ side at every bound and every horizon under any loss of input. On the $\SAT$ side we take the proposition's premise, a clean monitor that has decided $\SAT$ on the verdict wire. Under the nine relations of \cref{grdtlgn:subsec:exp-bmc} together with the envelope input model, the two-copy query from the first tick over $20$ ticks is unsatisfiable at bounds $1$ to $4$ for erasures of any trits and of whole atoms. Each answer sits beside a replayed witness that the premise is reachable with the degraded monitor at $0$ on the compared wire, and one that the composite's forbidden value is reachable, under the same clauses. At bounds $1$ to $3$ the statement holds at every horizon under the nine relations, and so under the input model of record (\cref{grdtlgn:app:tube}). This follows from \cref{grdtlgn:prop:degradation}, because the learned circuit alone conforms on the $\SAT$ side at bounds $1$ to $3$ at every horizon under the nine relations and is information monotone. At bound $4$ it holds at every horizon under any input model, because the circuit's chained wire $0$ reads $-1$ from no state with any input. This composite reads balanced accuracy $0.776$, beside $0.799$ for the reported composite and $0.793$ for the LSTM.

\subsection{The Check on the Standalone Circuits (RQ3)}
\label{grdtlgn:subsec:exp-bmc}

\noindent\textbf{Input model.} The solver quantifies over input sequences that are codes the thermometer encoder can produce and that obey nine relations between the corpus's channels. The first five are the atoms' ranges ($N,Y\geq 0$, $T\in[0^\circ,180^\circ]$, $P\in[-90^\circ,90^\circ]$), their grids ($S_u$ counts feet and $X$ is a multiple of $1/40$), $N\leq L_g$, $|P|\leq T$, and a change of $X$ of at most $1/40$ per tick. The other four are each side channel's range, $S_u$ against the usable-support channel over its window, a pair of joint-imbalance channels, and a sign change of the yaw rate against $Y$. Six of them follow from how the channels are computed alone. For instance $X$ is a $40$-tick trailing mean of a $0$ or $1$ indicator, so it moves by at most $1/40$, and $P$ and $T$ are angles of one unit vector, so $|P|\leq T$. The other three also use constants fixed on the training split, the side channels' cut points, the support window and the yaw-rate scale. All nine hold on every one of the $5{,}570{,}154$ training and $1{,}116{,}000$ validation ticks. They state what the recorder can produce. The nine relations also contain the input model of record, the policy-free reachable tube of the Spot plant intersected with three exact recorder rules and a block on the trunk's position under the real-robot premise. The solver shows that every input sequence the model's clauses admit obeys the thermometer codes and all nine relations, from the first tick and on every $20$-tick stretch after it (\cref{grdtlgn:app:tube}). Every $\SAT$-side certificate below therefore also holds under the model of record, with its horizon and its start states unchanged.

\begin{table}[t]
  \centering\footnotesize
  \caption{Standalone circuits with a $\SAT$-side certificate under the nine relations, from the first tick, that read $\SAT$ on the validation runs. The premise says whether the certificate holds from every circuit state, from every state of a proved closed set, or for the first $20$ ticks. Decisiveness, at the smallest certified bound, and $\SAT$ recall are shares of the decided-$\SAT$ ticks. Opposite is the share of all decided ticks with the opposite verdict. Excl.\ $\VIOL$ gives the bounds at which the circuit also conforms to the excluded-$\VIOL$ clause~\eqref{grdtlgn:eq:viol-excluded}, from the first tick at the same horizon. The premise column refers to the $\SAT$-side certificate.}
  \label{grdtlgn:tab:certificate}
  \begin{tabular}{lllccccc}
    \toprule
    Circuit & Bounds & Excl.\ $\VIOL$ & Premise & Decisiveness & $\SAT$ recall & Opposite & Bal. acc. \\
    \midrule
    A3 & 2 to 4 & 1 to 3 & any state & 0.934 & 0.934 & 0.044 & 0.580 \\
    B12 & 2 to 4 & & any state & 0.856 & 0.856 & 0.035 & 0.605 \\
    A1 & 4 & 3 & any state & 0.999 & 0.833 & 0.018 & 0.646 \\
    B0 & 4 & & any state & 1.000 & 0.847 & 0.023 & 0.645 \\
    A0$'$ & 4 & 3 & any state & 1.000 & 0.943 & 0.017 & 0.651 \\
    B0$'$ & 4 & & any state & 1.000 & 0.846 & 0.026 & 0.645 \\
    B27 & 3 to 4 & 2 to 3 & closed set & 1.000 & 0.952 & 0.047 & 0.575 \\
    C54$'$ & 4 & & closed set & 0.977 & 0.828 & 0.023 & 0.625 \\
    B2$'$ & 4 & 3 & 20 ticks & 0.999 & 0.878 & 0.081 & 0.562 \\
    \bottomrule
  \end{tabular}
\end{table}

\noindent\textbf{Certificates.} \cref{grdtlgn:tab:certificate} lists the nine standalone circuits that hold a $\SAT$-side certificate under the nine relations and read $\SAT$ on the validation runs. Eight hold at every horizon, six from every circuit state and two, B27 and C54$'$, from a closed set of states. For the six, the step at depth $0$ with every state trit free and the $20$-tick bounded query with a fresh free state at every tick are unsatisfiable at every certified bound. The $\SAT$-side property therefore holds at each tick after the first whatever the circuit's state (\cref{grdtlgn:subsec:bmc}). Each closed set is a list of allowed values per state trit, proved to contain the start and to be kept by every admissible tick. As a control, the proof no longer holds when we strike one value that the circuit reaches. B2$'$ holds for the first $20$ ticks.

\noindent\textbf{Decisiveness.} At its smallest certified bound, the compared trit of each of the nine circuits is definite on $0.856$ to $1.000$ of the decided-$\SAT$ ticks, and the circuits read $\SAT$ on $0.828$ to $0.952$ of them (\cref{grdtlgn:tab:certificate}).

\noindent\textbf{What the certificates say.} Six of the eight every-horizon certificates have bound $3$ or $4$ as their smallest certified bound. They forbid a reading of $\rho$ below $-10/17$ or $-14/17$ against a decided $\SAT$. A3 and B12 hold bound $2$. Whenever the exact online monitor has decided that the specification holds, these two circuits never vote more than one code threshold across zero against it. No recorded validation tick contradicts any certified $\SAT$-side bound. A $\SAT$-side certificate bounds false alarms of a given depth where the monitor already knows the run is safe.

\noindent\textbf{Where the monitor has excluded $\VIOL$.} A3, A1, A0$'$, B27 and B2$'$ also conform to the excluded-$\VIOL$ clause~\eqref{grdtlgn:eq:viol-excluded} (\cref{grdtlgn:tab:certificate}). A3 holds it from bound $1$, B27 from bound $2$, and A1, A0$'$ and B2$'$ at bound $3$. For A3, A1 and A0$'$ the $20$-tick bounded query from the first tick and the step at depth $0$ with every state trit free are unsatisfiable at these bounds, so the clause holds at every horizon. B27 holds it at every horizon by the same queries with the step from its closed set, and B2$'$ for the first $20$ ticks. Each answer sits beside a reachable premise and a reachable forbidden value under the same clauses. At bound $b$ the clause forbids a reading of $\rho$ below $-(3+4b)/17$ where every completion of the run has $\rho>-1/17$, so A3 never reads $\rho$ below $-7/17$ where the exact online monitor has excluded $\VIOL$. By \cref{grdtlgn:prop:clauses} the excluded-$\VIOL$ clause at bound $b$ gives the $\SAT$ clause at bound $b+1$, and on each of these five circuits the new clause holds one bound below its smallest certified $\SAT$-side bound. No recorded validation tick contradicts the excluded-$\VIOL$ clause at a certified bound.

\subsection{Input Dropout and Noise (RQ4)}
\label{grdtlgn:subsec:exp-price}

RQ4 asks what the third value does when the input is lost or perturbed and when every gate is information monotone, and \cref{grdtlgn:app:noise} answers it. Under single-atom dropout the composite (one seed) flips $8.5\%$ of its own decided verdicts on average over the atoms, the LSTM (median of eight seeds) $8.6\%$ and the standalone circuits A0 to A3 $14$ to $27\%$. The information-monotone circuits flip none. Under bias plus low-pass noise of one code band, the composite takes the opposite sign on $0.06\%$, the perturbed monitor on $0.07\%$ and the noise-trained LSTM on $0.17\%$. Each share counts the exact monitor's decided verdict-pair trits on which that object commits.

\section{A Second Demonstration: Aircraft Collision Avoidance}
\label{grdtlgn:sec:testbed}

The parkour certificates quantify over the relations of the recorder. The second demonstration poses the same check over a plant. We build a two-aircraft encounter simulator whose dynamics are linear once the discrete choices of a tick are fixed. The solver can then quantify over a set of input sequences that contains every encounter the simulator produces, and we run the pipeline of \cref{grdtlgn:sec:experiments} on it.

\subsection{Setup}
\label{grdtlgn:subsec:cas-setup}

\noindent\textbf{Plant and corpus.} Two aircraft fly at one-second ticks. Each carries its horizontal velocity as a vector $v$ and takes its turn rate $\omega$ from a finite set, so one tick is
\begin{equation}
v'=R(\omega)\,v,\qquad p'=p+A(\omega)\,v,
\label{grdtlgn:eq:cas-plant}
\end{equation}
with fixed matrices per turn rate (\cref{grdtlgn:app:cas-containment}). The ownship flies straight. The intruder takes one of the turn rates $0$, $\pm 1.5$ and $\pm 3$ degrees per second at every tick, and its vertical acceleration is bounded by $g/8$ and its rate by $2{,}500$ feet per minute. A vertical avoidance logic in the manner of TCAS~II, which we call the rule logic, issues advisories with its strengthening, weakening and reversal rules and its minimum advisory duration. Its weakening projection, the encounter distribution and the horizontal rule are our design. A second policy, the VerticalCAS table regenerated from its Markov decision process~\citep{julian2019guaranteeing}, is never seen in training and serves for accuracy. A pilot model at four quality levels, prompt, standard, degraded and poor, differs in response delay and compliance. A near mid-air collision is a vertical separation below $100$ feet with a horizontal range below $500$ feet at horizontal closest approach. In a calibration sweep separate from the corpus, $8{,}192$ encounters per level simulated for $100$ ticks, the rule logic leaves $0$, $8$, $29$ and $360$ of them with a near mid-air collision, from prompt to poor. Every encounter is simulated for $120$ ticks and scored on its ticks $0$ to $59$. The specifications below read at most $52$ ticks ahead, so every future window of a scored tick reads recorded data. The fit population is the rule logic's training split at the four levels ($32{,}768$ encounters). The held-out population is its validation split ($8{,}192$), and the out-of-design population the table policy's validation split ($8{,}192$). A third split is reserved and was not read.

\noindent\textbf{Specification.} The atoms are $N$, no advisory in force, $C$, the pilot's vertical rate complies with the advisory, $Z$, the advisory has weakened to a level-off or cleared, and $W$, a vertical separation of at least $350$ feet. The lead specification is
\begin{equation}
H_{[0,25]}\Big(N \vee \lozenge_{[0,15]}\big(C\;\mathbf{U}_{[0,25]}\;(Z\wedge\square_{[0,12]}W)\big)\Big),
\label{grdtlgn:eq:cas-lead}
\end{equation}
which requires that at every tick of the last $26$ seconds one of two things holds. Either no advisory is in force, or within $15$ seconds the pilot complies and keeps complying until, within $25$ seconds more, the advisory has weakened or cleared, after which the separation holds for $12$ seconds. Its state bound by the register count of the R-DTLGN paper is $B(\varphi)=107$ with a forward reach of $52$ ticks. The exact online monitor decides the verdict on $45.3\%$ of the held-out ticks.

\noindent\textbf{Circuits.} We train the gated and the ungated cell at $32$ state trits, $32$ seeds each, with the two-label loss. We harden every seed against the soft target rounded at $\pm\tfrac13$ in the NM vocabulary, on a calibration set of $128$ fit encounters of $60$ ticks. Each cell reads the $32$ thermometer trits of the four atoms and $26$ side channels of the plant state, $58$ input trits per tick. The side channels computed from the time to closest approach are left out.

\noindent\textbf{Baselines.} The first baseline is an LSTM of hidden size $94$ on the four real-valued atom margins, the seed with the lowest validation error of $8$. The others are the exact online monitor alone, a memoryless lookup from the current tick's specification trits to the label, and the constant label. The constant label is $\SAT$ on this population.

\subsection{Accuracy}
\label{grdtlgn:subsec:cas-accuracy}

Of the $38$ circuits that decide both verdicts on the held-out population, the solver checks the two of each cell with the highest balanced accuracy, gated seeds 28 and 21 and ungated seeds 1 and 8. \cref{grdtlgn:app:cas-accuracy} reports the accuracy of every monitor. The best gated and ungated circuits, seeds 28 and 1, reach balanced accuracy $0.597$ and $0.629$. They commit on $89.0$ and $94.0\%$ of the exact monitor's decided ticks and give the opposite verdict on $0.76$ and $0.45\%$ of them. Gated seed 28 raises a correct $\VIOL$ before the exact monitor on $83.5\%$ of the $2{,}676$ held-out encounters with a violation. An encounter counts when the circuit's first $\VIOL$ is correct and comes before the exact monitor's first decided $\VIOL$. On $770$ of those encounters the exact monitor decides no $\VIOL$ within the scored ticks, and a correct first $\VIOL$ there counts as earlier with no lead to measure. The lead is measured on the $1{,}879$ encounters on which the exact monitor decides a $\VIOL$ and the circuit's first $\VIOL$ is correct, and its median is $9\,\mathrm{s}$.

\subsection{The Check over the Plant's Encounters}
\label{grdtlgn:subsec:cas-bmc}

\begin{figure*}[t]
  \centering
  \begin{minipage}[t]{0.46\textwidth}
    \centering
    \includegraphics[width=\linewidth]{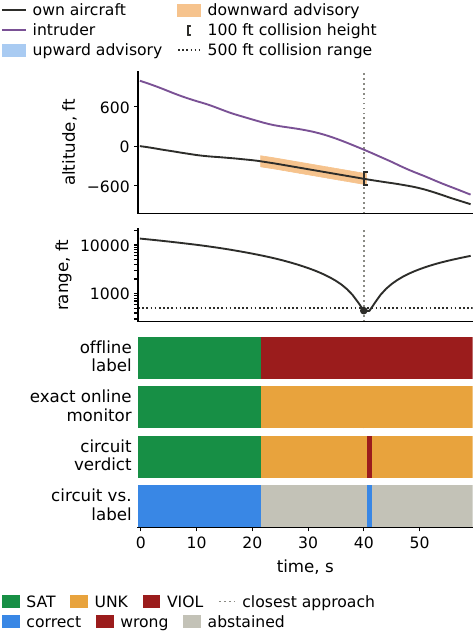}
    \\ \textbf{(a)} standard pilot
  \end{minipage}\hfill
  \begin{minipage}[t]{0.46\textwidth}
    \centering
    \includegraphics[width=\linewidth]{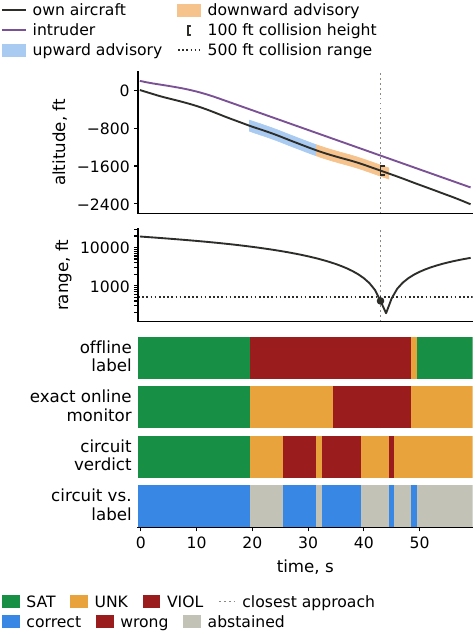}
    \\ \textbf{(b)} poor pilot
  \end{minipage}
  \caption{Two held-out encounters of the lead specification~\eqref{grdtlgn:eq:cas-lead} under the rule logic, read by the hardened gated circuit of seed 28. Top to bottom: the altitudes of the ownship and the intruder relative to the ownship's first-tick altitude, with the advisory in force shaded (upward for a climb or do-not-descend command, downward for a descend or do-not-climb command) and the $\pm 100$-foot collision height at horizontal closest approach; the horizontal range with the $500$-foot collision range; and the offline label, the exact online monitor, the circuit's verdict and its agreement with the label.}
  \label{grdtlgn:fig:cas-encounter}
\end{figure*}

\noindent\textbf{Input model.} We pose the property of \cref{grdtlgn:def:tolerance} against the exact online monitor of~\eqref{grdtlgn:eq:cas-lead} with the advisory left free. A certificate therefore covers every policy that obeys the logic's allowed-transition table and its timing rules, which the rule logic does. A certificate also covers every straight-line time to closest approach from $30$ to $45$ seconds and every pilot-quality level, from the first tick with every state trit $0$ and no history. The query uses a relaxation of the plant that contains its encounters in exact arithmetic. The turn matrices are rational with a bounded error term per tick, and the initial set is a finite union of polyhedra that contains the generator's initial states. The collision flag is free inside the band where the range is approximated, and the seven horizontal inputs are free. An unsatisfiable answer therefore holds for every encounter of the plant in exact arithmetic. \Cref{grdtlgn:app:cas-containment} shows each containment. The solver shows it in exact arithmetic for the initial set, the rounded turn matrices with their error term, the collision band and the turn hull, and the code shows it for the remaining free choices. The inclusions hold for the plant in exact arithmetic. The circuits' output wires are monotone for every state and input, so a certificate at bound $b$ carries to every larger bound.

\begin{table}[t]
  \centering\footnotesize
  \caption{The check on the aircraft testbed, lead specification~\eqref{grdtlgn:eq:cas-lead}, from the first tick. The $15$-tick certificates are over the relaxation of the plant with the advisory free, and the every-tick certificate of gated seed 28 is over the closed relaxation.}
  \label{grdtlgn:tab:cas-certificate}
  \begin{tabular}{@{}ll@{}}
    \toprule
    Circuit & $\SAT$-side certificate \\
    \midrule
    Gated, seed 28 & every tick, bounds 1 to 4, from its closed set, closed relaxation \\
    Gated, seed 21 & first 15 ticks, bounds 1 to 3 \\
    Ungated, seed 1 & first 15 ticks, bounds 1 to 4 (tighter turn relaxation) \\
    Ungated, seed 8 & first 15 ticks, bounds 1 to 4 \\
    \bottomrule
  \end{tabular}
\end{table}

\noindent\textbf{Certificates.} \cref{grdtlgn:tab:cas-certificate} gives the verdicts. All four circuits hold the $\SAT$ side for the first $15$ ticks of every encounter the relaxation admits. Ungated seed 1 holds under a tighter relaxation, in which the intruder's turn is the straight step plus a bounded change per tick that covers every turn rate.

\noindent\textbf{The closed relaxation.} For the every-horizon certificate of gated seed 28 we close the relaxation of the input model over both advisory policies and over the simulator's arithmetic. The advisory is free at every tick, any one of the nine with no allowed-transition table and no timing rule, and every clause the advisory drives is kept, among them the advisory in force under dropout, the pilot's delay and compliance and the alert timer. Every relation the simulator computes in $32$-bit floating point carries an error allowance of at least $3.3$ times its derived rounding bound, and the clauses read the simulator's own $32$-bit values. Every simulated encounter of both advisory policies lies inside the closed relaxation. On the fit split and on fresh draws of the rule logic and of the table policy at the four pilot-quality levels, $131{,}072$ encounters and $15{,}728{,}640$ ticks, no tick lies outside it (\cref{grdtlgn:app:cas-containment}).

\begin{figure}[t]
  \centering
  \begin{minipage}[c]{0.46\textwidth}
    \centering
    \includegraphics[width=\linewidth]{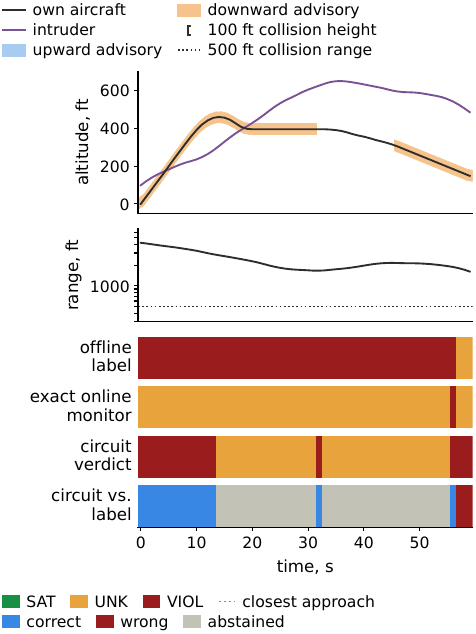}
  \end{minipage}\hfill
  \begin{minipage}[c]{0.5\textwidth}
    \caption{A held-out encounter of a standard pilot under the rule logic, read by the hardened gated circuit of seed 28, with the rows of \cref{grdtlgn:fig:cas-encounter}. The pilot receives downward advisories only, from $0$ to $31\,\mathrm{s}$ and from $46$ to $72\,\mathrm{s}$. Horizontal closest approach comes at $72\,\mathrm{s}$, after the scored ticks, with a horizontal miss of $293$ feet and a vertical miss of $397$ feet, and the encounter ends without a near mid-air collision. Of the $8{,}192$ held-out encounters, $9$ meet three conditions. The label is $\VIOL$ on some tick, the circuit reads the exact online monitor's verdict wherever the monitor decides, and the circuit's first $\VIOL$ is labelled $\VIOL$ and comes before the monitor's first decided $\VIOL$. This encounter has the largest lead among them. The circuit first reads $\VIOL$ at the first tick, $56\,\mathrm{s}$ before the exact online monitor decides $\VIOL$, and agrees with the monitor on the one tick the monitor decides.}
    \label{grdtlgn:fig:cas-early}
  \end{minipage}
\end{figure}

\noindent\textbf{Every tick.} Gated seed 28 holds at every tick on the closed relaxation. Its closed set leaves $25$ of the $32$ state trits at $0$ and the other $7$ free. The solver proves that the set contains the start state and is closed under one tick with every input trit free, so the set depends on no plant, no advisory policy and no arithmetic. As a control, the proof no longer holds when we strike one value that the circuit reaches. The step at depth $0$ (\cref{grdtlgn:subsec:bmc}) asks for a contradiction at a single tick, from any state of the set, with the monitor's history under the closed relaxation. We run it once for each count $0$ to $25$ of positions before tick $0$, so the checked tick ranges over every tick from the first. All $104$ queries, $26$ at each bound from $1$ to $4$, are unsatisfiable. From the first tick, for every encounter the simulator produces under either advisory policy, wherever the exact online monitor has decided $\SAT$, this circuit therefore never reads $\VIOL$. The answer is not vacuous. On $16{,}384$ simulated encounters, at every count of positions the checked tick takes the forbidden value in at least $558$ encounters and the monitor decides $\SAT$ there in at least $4{,}863$. No held-out encounter contradicts its $\SAT$-side certificate in $120$ ticks. \cref{grdtlgn:fig:cas-encounter} shows two held-out encounters read by this circuit. On the encounter of \cref{grdtlgn:fig:cas-early} it first reads $\VIOL$ $56\,\mathrm{s}$ before the exact online monitor decides $\VIOL$.

\noindent\textbf{Decisiveness.} On the held-out encounters this circuit's compared trit is definite on $95.8\%$ of the decided-$\SAT$ ticks at every bound from $1$ to $4$, and on all of them in the first $15$ ticks. It takes the forbidden value on no decided-$\SAT$ tick at any bound from $0$ to $4$ over the $120$ recorded ticks of the held-out and the fit encounters. A recorded encounter shows the forbidden value at its first tick at every certified bound, so none of these certificates is vacuous.

\noindent\textbf{Where the monitor has excluded $\VIOL$.} The $15$-tick certificates use the relaxation of the plant with the advisory free. Over that relaxation, gated seed 28 also conforms to the excluded-$\VIOL$ clause~\eqref{grdtlgn:eq:viol-excluded} at every bound from $0$ to $3$, at every tick from its closed set. The $15$-tick bounded query from the first tick is unsatisfiable at each of these bounds. So is the step at $k=1$ from the set, run once for each count $0$ to $11$ of positions before tick $0$. Where no position precedes tick $0$, the step starts the plant from any state within its static bounds. The premise and the forbidden value are both reachable beside every bounded answer and beside that step. At bound $0$ the circuit therefore never casts a $\VIOL$ vote where the exact online monitor has excluded $\VIOL$. By \cref{grdtlgn:prop:clauses} this gives the $\SAT$ clause at bound $1$ on the same relaxation. No held-out or fit encounter contradicts the excluded-$\VIOL$ clause at any bound in $120$ ticks.

\FloatBarrier
\section{Conclusion}
\label{grdtlgn:sec:conclusion}

Hardened into ternary circuits, a learned online STL monitor and the exact online monitor live in the same logic, so one solver can compare them exactly and one circuit can compose them. The comparison is conformance at a tolerance bound on the code of the robustness, answered by bounded model checking and extended to every horizon by $k$-induction. Decisiveness tells an earned certificate from a vacuous one. The composite passes the exact monitor's trit wherever the monitor has decided a threshold. It holds all four clauses of the property at every bound and every horizon by construction, and it matches the LSTM in balanced accuracy on the parkour corpus ($0.799$ against $0.793$). Its learned part adds $\VIOL$ commitments where the monitor is silent. On the standalone parkour circuits that read $\SAT$, the check found nine $\SAT$-side certificates at bounds $2$ to $4$, eight at every horizon and one for $20$ ticks. It also found five certificates of the clause where the monitor has excluded $\VIOL$, from bounds $1$ to $3$, each one bound below its circuit's smallest $\SAT$-side bound. On the aircraft testbed it found one circuit certified at every horizon, over a relaxation that contains the simulator's encounters, and three for the first $15$ ticks under the rule logic's transition table and timing rules, with the plant in exact arithmetic. Where the gates respect the information order, the third value behaves as the logic says it should. Circuits whose every gate is information monotone flip no verdict under a dropped atom, while the unrestricted circuits, the composite and the LSTM flip $8.5$ to $27\%$ of theirs.

\noindent\textbf{Future work.} A Kleene if-then-else in place of the multiplexer keeps the stored trit on selector $+1$, writes the candidate on $-1$ and keeps what the two agree on at $0$. Once the learned gates are hardened in the information-monotone vocabulary, it would make the gated cell information monotone by architecture. It would give the composite a two-sided learned part covered by \cref{grdtlgn:prop:degradation}. Solver counterexamples could return to distillation as training traces, under a floor on held-out accuracy. Atoms restricted to onboard-observable quantities, with sensor noise entering through the input code's $0$, would carry the parkour monitor to a physical robot.

\subsubsection*{Broader Impact Statement}

The monitors studied here flag hazards in robots and aircraft. The certificates we report hold at stated tolerance bounds, under stated input models, wherever the exact monitor has decided that a run is safe or has excluded a violation. The composite's guarantee on decided thresholds, all four clauses at every bound, holds for every input, and we measure what its learned part adds on the undecided ticks on simulated runs.

\bibliography{references}
\bibliographystyle{tmlr}

\appendix
\crefalias{section}{appendix}\crefalias{subsection}{subappendix}
\section{Additional Hardening Runs}
\label{grdtlgn:app:variants}

\subsection{The 32-Seed Batch}
\label{grdtlgn:app:batch}

The batch B0 to B31 repeats the recipe of the four-seed batch. It trains as one stack, and we harden its seeds one by one in order of the soft networks' validation error. Of its $32$ sweeps, $31$ stopped on their own. Of those $31$, $13$ decide both verdicts with their verdict-pair trits of the opposite sign to the monitor's decided trits on $1.3$ to $5.7\%$. On this population the opposite-sign share falls as the abstention rises, seed by seed. B29 lowers it to $1.3\%$ at balanced accuracy $0.641$, and B28, the best by balanced accuracy, reaches $0.658$ at the same share. Under the nine relations three circuits of this batch hold an every-horizon $\SAT$-side certificate, B0, B12 and B27, and B27 also holds the excluded-$\VIOL$ clause at every horizon from bound $2$ (\cref{grdtlgn:tab:certificate}).

\subsection{Information-Monotone Hardening}
\label{grdtlgn:app:im}

The information-monotone circuits of RQ4 start from the same soft networks in three ways. The first is the per-neuron rounding restricted to the $194$ non-constant information-monotone gates by Hamming distance over the nine table entries, with the sweep kept inside that vocabulary against the same soft target. The second replaces every out-of-vocabulary gate of the hardened circuit, in output-to-input order, by the in-vocabulary candidate with the least error given the circuit as it stands. The third is a vocabulary penalty during training that pulls every neuron's soft table toward its nearest in-vocabulary table before the same rounding and sweep. We run each for the $194$-gate vocabulary and for the $17$ gates that are both numerically and information monotone. We run them on the gated cell and on the ungated cell of the R-DTLGN paper, whose learned part is then information monotone as a whole.

The Hamming-nearest warm start moves $918$ to $956$ of the $1{,}055$ to $1{,}087$ learned gates into the $194$-gate vocabulary and $1{,}017$ to $1{,}055$ into the $17$-gate one. Training under the vocabulary penalty at the commitment penalty's own weight moves $152$ to $187$ of the $1{,}087$ rounded tables into the class, against $131$ to $150$ without it, and costs the soft network nothing. At a hundred times that weight the penalty puts $514$ to $676$ of the rounded tables in the class at a cost of at most $0.01$ in the soft network's balanced accuracy. Under the hundredfold penalty, the hardened circuit of gated seed $2$ in the $194$-gate vocabulary has every one of its $1{,}087$ learned gates in the class. That circuit commits on $43.7\%$ of the monitor's decided pair ticks, reads the both-zero pair on $56.2\%$ of them, and reaches balanced accuracy $0.527$. For each of the $13$ ungated in-vocabulary circuits that decide a verdict, the solver unrolls two copies over $20$ ticks with one atom's trits fixed to $0$ in the second, under the envelope input model of \cref{grdtlgn:app:envelope}. The copies never differ by a flipped verdict trit or by an abstention raised to a decision, on any of the seven atoms, while the full-input copy decides. The four ungated circuits in the unrestricted vocabulary rise on every atom and two of them flip, with every witness replayed. The four gated circuits under the hundredfold penalty never flip.

\section{Per-Checkpoint Results}
\label{grdtlgn:app:checkpoints}

The teacher's four training checkpoints are at $25{,}000$, $30{,}000$, $35{,}000$ and $39{,}999$ iterations, and every figure in \cref{grdtlgn:sec:experiments} pools their validation runs. \cref{grdtlgn:tab:checkpoints} reads each monitor per checkpoint beside the label's own composition. The label gets harder as the policy improves. The violated share of the scored ticks falls from $78.3\%$ at the first checkpoint to $70.1\%$ at the last, and the exact online monitor's decided share of the verdict pair rises from $26.7\%$ to $32.5\%$. A1's opposite-sign share stays between $1.2$ and $2.3\%$ across the four checkpoints. Its abstention stays between $9.7$ and $16.2\%$, highest at the checkpoint whose label has the lowest violated share. The composite's and the LSTM's balanced accuracy rise with the policy, from $0.767$ to $0.805$ and from $0.773$ to $0.801$.

\begin{table*}[t]
  \centering\footnotesize
  \caption{Every monitor per training checkpoint of the teacher policy, validation split, after the AND chain. Label $\VIOL$ is the share of violated ticks in the label, and monitor decides is the exact online monitor's decided share of the verdict-pair ticks. Opposite and abstains are the shares of the monitor's decided verdict-pair trits on which the circuit takes the opposite sign or reads $0$. The composite column gives balanced accuracy, median of 4 seeds, and the LSTM column opposite sign and balanced accuracy, median of 8 seeds.}
  \label{grdtlgn:tab:checkpoints}
  \resizebox{\textwidth}{!}{%
  \begin{tabular}{lccccccc}
    \toprule
    Checkpoint & Runs & Label $\VIOL$ & Monitor decides & A3 (opposite / abstains) & A1 (opposite / abstains) & Composite & LSTM (opposite / bal.) \\
    \midrule
    25,000 & 501 & 78.3\% & 26.7\% & 4.9\% / 2.0\% & 1.2\% / 12.5\% & 0.767 & 0.22\% / 0.773 \\
    30,000 & 504 & 78.6\% & 27.7\% & 5.2\% / 1.5\% & 2.0\% / 9.7\% & 0.795 & 0.25\% / 0.786 \\
    35,000 & 506 & 68.9\% & 36.0\% & 6.8\% / 2.0\% & 2.3\% / 16.2\% & 0.817 & 0.23\% / 0.803 \\
    39,999 & 504 & 70.1\% & 32.5\% & 4.2\% / 1.4\% & 1.3\% / 12.2\% & 0.805 & 0.23\% / 0.801 \\
    \bottomrule
  \end{tabular}}
\end{table*}

\section{The Envelope Input Model}
\label{grdtlgn:app:envelope}

An earlier input model bounded each atom by what the training runs show. Its first-tick level is one seen at the first tick of a training run, and its level changes between consecutive ticks by at most the largest change seen for that atom in the $10{,}011$ training runs. It admits every training run by construction and every recorded validation tick. Every one of the $278$ solver counterexamples found under it, from $99$ circuits, violates at least one of the nine relations of \cref{grdtlgn:subsec:exp-bmc}, and $|P|\leq T$ alone rejects every one. Adding the envelope to the nine relations changes none of $1{,}080$ bounded answers, so the relations replace it as the input model of the certificates. The composite's solver checks of \cref{grdtlgn:subsec:exp-composite} and the dropout queries of \cref{grdtlgn:app:im} ran under the envelope.

\section{The Input Model of Record for the Parkour Certificates}
\label{grdtlgn:app:tube}

The input model of record is a model of the robot rather than of its policy. Its core is the policy-free reachable tube of the Spot plant. The tube contains the recorder's reading of every input sequence the plant can produce from its spawn set under any actuation within its torque ceilings and torque-speed lines, any terrain contact and gravity, and no constant in it is fitted to a recorded run. Three exact recorder rules tighten it. The position imbalance never exceeds the pair imbalance at the same sample. The clearance of the nearest body never exceeds the trunk's, because the trunk is one of the bodies. A rise of the slip cycle across a trit edge in one tick is carried by the tick's two new samples, so the slip trit reads high. A position block adds the course. The trunk's pose on its terrain cell's course decides four of the read channels, and recomputed from the pose and the course alone they equal the recorded channels on all $5{,}570{,}154$ training ticks. Under the real-robot premise the block also keeps the trunk within $5.94\,\mathrm{m}$ of its spawn at the first tick and within $24.40\,\mathrm{m}$ at tick $20$. The model of record is the intersection of the tube, the three rules and the position block under that premise. Every one of the $10{,}011$ training runs lies inside it, the $1{,}394$ crash runs included.

The solver shows that the nine relations of \cref{grdtlgn:subsec:exp-bmc} contain this model. On the input trits of $20$ ticks from the first tick, with the model's clauses and the encoder's image as clauses, we ask once for each relation for a sequence that breaks it on some tick. All nine queries are unsatisfiable, and so is the query for a word outside the thermometer codes. The tube's clauses for any later tick are its first-tick clauses without the two rules that hold only at the first tick, so they admit every later $20$-tick stretch of a run of the model. On those clauses, over a $20$-tick stretch at any later tick, the nine queries are unsatisfiable as well. Each relation spans at most $10$ consecutive ticks, so every instance of a relation in the windows of the per-tick check of \cref{grdtlgn:subsec:bmc} lies in such a stretch or in the first $20$ ticks. The relation clauses use no auxiliary variable, so each negation is exact.

Three controls stand beside these answers. Each query's clauses are satisfiable, and each of five stored sequences of the model, pinned, is admitted. With the codes alone and no clause of the model, each of the nine relations can be broken. The encoder's image is added as clauses that have, on every atom, the same $17$ codes as the model's membership test, and the $21$ sequences outside the image that the model's clauses alone admit are rejected once the image is added. The evaluator of the nine relations agrees with the solver. All $5{,}570{,}154$ training ticks obey the codes and the nine relations, and so do $20{,}000$ fresh $20$-tick sequences and $20{,}000$ fresh $64$-tick sequences drawn from the model by its own sampler, on every tick. Re-posed with the model's clauses in place of the nine relations, the $20$-tick base case of A3 at bound $2$ is unsatisfiable directly.

Every unsatisfiable answer behind the nine certificates of \cref{grdtlgn:tab:certificate} therefore stays unsatisfiable under the model of record. These are the $20$-tick base case, the per-tick check in its eight forms and the closed-set proofs of B27 and C54$'$, whose one-tick relations hold at every tick of every stretch. A3, B12, A1, B0, A0$'$ and B0$'$ hold their $\SAT$-side certificates at every horizon from every state, B27 and C54$'$ at every horizon from every state of their closed set, and B2$'$ for the first $20$ ticks. Each certificate stays non-vacuous inside the model. On the training runs, which lie inside it, the compared wire takes the forbidden value within the first $20$ ticks for eight of the circuits, on $44$ to $9{,}325$ runs per circuit and bound. For A1 at bound $4$ the solver returns a sequence under the model's clauses on which wire $0$ reads $-1$ at tick $3$, and the membership test places it inside the model on all $20$ ticks. The monitor's decided $\SAT$ and decided $\VIOL$ are both reached inside the model on training runs within the first $20$ ticks.

\section{Containment of the Plant by the Certificate's Input Model}
\label{grdtlgn:app:cas-containment}

The aircraft certificates of \cref{grdtlgn:subsec:cas-bmc} are unsatisfiable answers over a set of input sequences that the solver's clauses describe, and in several places these clauses relax the plant. An unsatisfiable answer speaks about the plant when every input sequence the plant produces lies in that set. We show the inclusion one relaxation at a time, for the plant of \cref{grdtlgn:eq:cas-plant} in exact real arithmetic with the configuration's constants. For every plant trajectory that starts in the encounter generator's initial set, we name the values of the solver's free variables that reproduce it. Where a solver can check a step, we check it with Z3. Beside each family of queries, a control that moves one bound past its true extreme comes back satisfiable, so no unsatisfiable answer comes from clauses that admit nothing.

\noindent\textbf{The plant.} The ownship flies straight, and the intruder takes a turn rate $\omega\in\{0,\pm 1.5,\pm 3\}\cdot\pi/180$ per second and moves by \cref{grdtlgn:eq:cas-plant} with the exact constant-rate arc
\begin{equation}
R(\omega)=\begin{pmatrix}\cos\omega & -\sin\omega\\ \sin\omega & \cos\omega\end{pmatrix},\qquad A(\omega)=\begin{pmatrix}\sin\omega/\omega & -(1-\cos\omega)/\omega\\ (1-\cos\omega)/\omega & \sin\omega/\omega\end{pmatrix},\qquad A(0)=I,
\label{grdtlgn:eq:cas-turn-maps}
\end{equation}
so both speeds keep their initial values, drawn in $[100,400]$ feet per second. Let $h$ be the intruder's altitude minus the ownship's and $\dot z_O$ and $\dot z_I$ the two vertical rates. Let $\kappa_{(l,u)}(\dot z,a)$ be the acceleration that moves a rate inside $(l,u)$ toward $a$ without passing an end of the interval, and $0$ outside it. One tick is then
\begin{equation}
h'=h+(\dot z_I-\dot z_O)+\tfrac12(a_I-a_O),\qquad \dot z_O'=\dot z_O+a_O,\qquad \dot z_I'=\dot z_I+a_I,\qquad a_I=\kappa_{(-41.67,\,41.67)}(\dot z_I,m),
\label{grdtlgn:eq:cas-vertical}
\end{equation}
where $m\in[-g/8,g/8]$ is the intruder's maneuver level. The ownship's acceleration is $a_O=\kappa_{(l_\beta,u_\beta)}(\dot z_O,\bar a_\beta+j)$ for the advisory $\beta$ the pilot flies, with a jitter $j\in\{-1,0,1\}$ (\cref{grdtlgn:tab:cas-advisories}). The pilot answers a new advisory after a delay and complies or refuses by one draw per started delay (\cref{grdtlgn:tab:cas-levels}). The logic reads the altitude and the intruder's rate with bounded sensing errors. The generator draws the straight-line time to closest approach $\tau_0$ from the integers $30$ to $45$, the vertical rates in $[-41.67,41.67)$ feet per second, and a vertical miss in $[-800,800)$ feet. It also draws the speeds, the intruder's heading, and a horizontal miss vector of length at most $1{,}000$ feet orthogonal to the relative velocity, and it starts with no advisory in force.

\begin{table}[t]
  \centering\footnotesize
  \caption{The nine advisories of the vertical channel: the ownship's nominal acceleration $\bar a_\beta$ while the pilot flies the advisory, and the open interval $(l_\beta,u_\beta)$ of vertical rates that do not comply with it, inside which the pilot accelerates. Rates in feet per second, accelerations in feet per second squared. The allowed-transition table permits the four strengthened advisories only from an advisory already in force.}
  \label{grdtlgn:tab:cas-advisories}
  \begin{tabular}{lcc}
    \toprule
    Advisory & $\bar a_\beta$ & $(l_\beta,u_\beta)$ \\
    \midrule
    clear of conflict & $3j$, free flight & $(-100,\,100)$ \\
    do not climb & $-8.33$ & $(0,\,100)$ \\
    do not descend & $8.33$ & $(-100,\,0)$ \\
    descend at 1,500 ft/min & $-8.33$ & $(-25,\,100)$ \\
    climb at 1,500 ft/min & $8.33$ & $(-100,\,25)$ \\
    strengthened descend at 1,500 ft/min & $-10.7$ & $(-25,\,100)$ \\
    strengthened climb at 1,500 ft/min & $10.7$ & $(-100,\,25)$ \\
    strengthened descend at 2,500 ft/min & $-10.7$ & $(-41.67,\,100)$ \\
    strengthened climb at 2,500 ft/min & $10.7$ & $(-100,\,41.67)$ \\
    \bottomrule
  \end{tabular}
\end{table}

\begin{table}[t]
  \centering\footnotesize
  \caption{The parameters of the aircraft plant that differ between the pilot-quality levels. Delays in seconds, sensing bounds in feet and feet per second. Compliance, advisory dropout and track dropout are per-draw probabilities, and the solver reads them only as possible or not. At an advisory dropout the issued advisory does not reach the pilot and the advisory in force stays as it was; at a track dropout the surveillance report is missing and the logic coasts its last estimate for one tick.}
  \label{grdtlgn:tab:cas-levels}
  \begin{tabular}{lcccccc}
    \toprule
    Level & Delay, initial / subsequent & Compliance & $\sigma_h$ & $\sigma_v$ & Advisory dropout & Track dropout \\
    \midrule
    prompt & 1 / 1 & 1 & 0 & 0 & 0 & 0 \\
    standard & 5 / 3 & 0.95 & 12.5 & 1 & 0 & 0 \\
    degraded & 7 / 4 & 0.9 & 25 & 2 & 0.05 & 0.05 \\
    poor & 12 / 8 & 0.6 & 100 & 6 & 0.25 & 0.2 \\
    \bottomrule
  \end{tabular}
\end{table}

\noindent\textbf{The relaxations.} Every polygonal reading of a horizontal vector uses $16$ rational outward normals, which bound the Euclidean norm as $0.98\,|x|\le\max_k\tilde u_k\cdot x\le(1+10^{-6})\,|x|$, an inequality Z3 confirms. \cref{grdtlgn:tab:cas-containment} lists the relaxations each certificate rests on.
\begin{itemize}
	\setlength{\itemsep}{1pt}
	\item[(R1)] \emph{The initial set} bounds the vertical rates and miss, the speeds, the miss vector and the relative speed by polygonal readings. A lower bound on a maximum is a disjunction, so the set is a finite union of polyhedra. Every generated state satisfies it, by facts of the generator that Z3 confirms one by one in exact arithmetic. Every recorded first state of the corpus lies inside it with a positive margin.
	\item[(R2)] \emph{The rational turn matrices} replace $R(\omega)$ and $A(\omega)$ by rationals with a per-tick error term of $10^{-8}$. Every entry is off by at most $2.33\cdot 10^{-12}$, so the one-tick error stays below $1.9\cdot 10^{-9}$, which Z3 confirms for the five turn rates.
	\item[(R3)] \emph{The collision flag and the polygonal range} are decided outside narrow bands around their cuts and free inside, and Z3 confirms over every state that some free choice reproduces the plant's flag and range trits.
	\item[(R4)] \emph{The advisory} is free under the logic's allowed-transition table and three timing rules on clears, reversals and weakenings. The rule logic obeys them by its code, and none of its $4{,}915{,}200$ recorded fit and held-out ticks breaks them.
	\item[(R5)] \emph{The seven horizontal inputs} are free trits, and a walk over the clauses' terms shows that none of the other $51$ inputs depends on a horizontal quantity.
	\item[(R6)] \emph{The turn hull} of ungated seed 1 replaces the turn by the straight step plus a change of at most $21.482591$ feet per second and $10.652340$ feet per tick, which the five exact turn maps stay inside, as Z3 confirms.
	\item[(R7)] \emph{The remaining free choices}, the maneuver level, the jitter, the sensing errors, the refusals, the dropouts, the pilot-quality level and $\tau_0$, are draws of the plant whose values always lie in the ranges the solver allows. This rests on reading the code.
	\item[(R8)] \emph{The closed relaxation} of seed 28's every-horizon certificate leaves the advisory free at every tick and keeps every clause the advisory drives. It gives every relation the simulator computes in $32$-bit floating point an error allowance, at least $3.3$ times the relation's rounding bound derived in exact fractions from the standard floating-point model and at least $5$ times its largest residual measured. The first-tick set, the sensing bounds, the range band and the rate caps of the free plant state widen with them. Every state the simulator reaches lies within the widened rate caps, since a clipped rate lands within one floating-point spacing of its cap. On the fit split and on fresh draws of both advisory policies at the four pilot-quality levels, $131{,}072$ encounters and $15{,}728{,}640$ ticks, every tick lies inside the closed relaxation and the encoder's $58$ trits equal the clauses' trits on every tick. Z3 confirms on $177$ sampled encounters, their first $15$ ticks pinned into the clauses, that the clauses admit each of them and reject each once its altitude is moved by $0.5$ feet at tick $5$.
\end{itemize}

\begin{table}[t]
  \centering\footnotesize
  \caption{Which relaxation each certificate of \cref{grdtlgn:tab:cas-certificate} rests on, and the evidence for each containment. Solver means that Z3 queries in exact arithmetic confirm the inclusion. Code means that the inclusion is argued from the plant's and the logic's code, with the corpus count given in the text. Terms means a walk over the clauses' terms. Derived and measured means rounding bounds derived in exact fractions and a check of every simulated tick of both advisory policies.}
  \label{grdtlgn:tab:cas-containment}
  \begin{tabular}{lll}
    \toprule
    Certificate & Relaxations & Evidence \\
    \midrule
    gated, seed 28, first 15 ticks & R1, R4, R5, R7 & R1 solver, R4 code, R5 terms, R7 code \\
    gated, seed 28, every horizon & R5, R7, R8 & R5 terms, R7 code, R8 derived and measured \\
    gated, seed 21, first 15 ticks & R1, R4, R5, R7 & as for seed 28 \\
    ungated, seed 1, first 15 ticks & R1, R3, R4, R6, R7 & R1, R3 and R6 solver, R4 and R7 code \\
    ungated, seed 8, first 15 ticks & R1, R4, R5, R7 & as for gated seed 28 \\
    \bottomrule
  \end{tabular}
\end{table}

\section{Input Dropout and Noise}
\label{grdtlgn:app:noise}

\cref{grdtlgn:tab:assurance} reads every configuration under single-atom dropout, one atom's trits fixed to $0$ for the whole run. It reads them on the object's own decided verdict ticks and against the exact online monitor's clean decisions, and over the $2{,}059$ strict pairs of the $128$ atom subsets. \cref{grdtlgn:tab:noise} reads every configuration under three perturbations of the atom margins before encoding, with the label kept clean. Two are a per-run bias plus low-pass noise of standard deviation one and two code bands with a four-tick time constant. The third is dropout bursts that blank an atom's trits for about ten ticks at a rate of $0.02$ per tick. Every learned object is read trained clean and trained under the one-band noise. The LSTM's abstention is a cut on its regressed $\rho$, placed on the training split at the median commitment of the noise-trained circuits, so the two are compared at matched commitment. One noise-trained seed abstains on about $29\%$ at every setting.

\noindent\textbf{The both-zero pair.} Hardening against the soft target keeps the both-zero verdict pair where the soft network emits it. A1 reads it on $10.8\%$ of the monitor's decided ticks and $24.4\%$ of its open ticks, A0 and A2 on $0.3\%$ and $1.7$ to $2.3\%$, and A3 never. The LSTM emits it on none of its $8$ seeds, as \cref{grdtlgn:prop:pair} requires. This abstention is a measured behaviour of the hardened circuits.

\noindent\textbf{Information-monotone circuits.} The circuits hardened inside the IM or the NM$\,\cap\,$IM vocabulary (\cref{grdtlgn:app:im}) flip no decided verdict under single-atom dropout. For the ungated ones the solver finds no input sequence on which a dropped atom flips an output trit or raises it from $0$.

\noindent\textbf{Dropout and noise across the monitors.} Under single-atom dropout (\cref{grdtlgn:tab:assurance}) the four standalone circuits flip $14$ to $27\%$ of their own decided verdicts on average over the atoms, the composite $8.5\%$ and the LSTM $8.6\%$. The information-monotone circuits flip none. Under noise on the atom margins (\cref{grdtlgn:tab:noise}), training under noise flattens the GR-DTLGN's error. The composite passes the perturbed monitor's decided trits through. Wherever a decided trit of the perturbed monitor has the sign opposite to the clean code, the composite follows it, at one and at two bands. Where the perturbation leaves a threshold undecided, the learned part fills it. Under dropout bursts the perturbed monitor contradicts none of the clean decisions and abstains on $58.1\%$ of them. In the two noise columns the composite's share lies just below the perturbed monitor's, although it follows every opposite-sign trit of that monitor. Each share is taken over the trits the object commits on, and the composite commits on more of them.

\begin{table*}[t]
  \centering\footnotesize
  \caption{Single-atom dropout on the validation split, after the AND chain. A dropout fixes one atom's trits to $0$ for the whole run, for each of the seven atoms. Preserved (mean over atoms / worst atom), dropped to $0$, and flipped (mean / worst) are shares of the object's own decided verdict ticks. Opposite sign is the share of the exact online monitor's clean decided verdict-pair trits on which the object takes the opposite sign, clean and under the dropout (mean over atoms). Over the $2{,}059$ strict pairs of atom subsets, the monotone share is the share of pair ticks at which the verdict pair is equal or less determined with more atoms dropped, and sign flips is the share at which a decided sign flips. The LSTM's dropped margin reads $0$ for the whole run, and its line gives medians of 8 seeds.}
  \label{grdtlgn:tab:assurance}
  \resizebox{\textwidth}{!}{%
  \begin{tabular}{lcccccc}
    \toprule
    Object & Preserved & Dropped & Flipped & Opposite sign (clean $\to$ dropout) & Monotone share & Sign flips \\
    \midrule
    Exact online monitor alone & 0.674 / 0.086 & 0.326 & 0 / 0 & 0 $\to$ 0 & 1 & 0 \\
    A0 & 0.822 / 0.730 & 0.007 & 0.171 / 0.270 & 0.037 $\to$ 0.220 & 0.650 & 0.344 \\
    A1 & 0.811 / 0.708 & 0.049 & 0.140 / 0.290 & 0.019 $\to$ 0.235 & 0.862 & 0.061 \\
    A2 & 0.713 / 0.674 & 0.019 & 0.268 / 0.325 & 0.036 $\to$ 0.376 & 0.945 & 0.043 \\
    A3 & 0.774 / 0.678 & 0.028 & 0.198 / 0.284 & 0.053 $\to$ 0.298 & 0.866 & 0.067 \\
    Composite, seed 0 & 0.909 / 0.825 & 0.007 & 0.085 / 0.175 & 0 $\to$ 0.231 & 0.933 & 0.039 \\
    LSTM, 7 real margins (median of 8) & 0.864 / 0.750 & 0.049 & 0.086 / 0.183 & 0.004 $\to$ 0.153 & 0.836 & 0.100 \\
    Gated, IM vocabulary, penalty $\times 100$, seed 0 & 0.927 / 0.730 & 0.073 & 0 / 0 & 0.138 $\to$ 0.120 & 0.9998 & 0 \\
    Ungated, IM vocabulary, Hamming warm start, seed 3 & 0.866 / 0.649 & 0.135 & 0 / 0 & 0.013 $\to$ 0.009 & 1 & 0 \\
    \bottomrule
  \end{tabular}}
\end{table*}

\begin{table*}[t]
  \centering\footnotesize
  \caption{Input perturbation on the validation split, after the AND chain, medians over seeds and three draws. Each cell is taken over the clean exact online monitor's decided verdict-pair trits. It gives the share of those the object commits on that take the opposite sign / the share on which the object abstains. The noise columns are bias plus low-pass noise of $\sigma$ code bands with $\tau=4$ ticks, and the bursts column is dropout bursts at $0.02$ per tick. The LSTM's cut is placed at the noise-trained circuits' median commitment. The noise-trained GR-DTLGN line is the three seeds whose sweep stopped on its own.}
  \label{grdtlgn:tab:noise}
  \resizebox{\textwidth}{!}{%
  \begin{tabular}{lcccc}
    \toprule
    Object & clean & $\sigma=1$ band & $\sigma=2$ bands & bursts $0.02$ \\
    \midrule
    Exact online monitor on the perturbed trits & 0 / 0 & 0.0007 / 0.079 & 0.032 / 0.284 & 0 / 0.581 \\
    GR-DTLGN trained under noise (3 hardened seeds) & 0.042 / 0.078 & 0.044 / 0.083 & 0.072 / 0.132 & 0.182 / 0.205 \\
    GR-DTLGN trained clean (4 seeds) & 0.044 / 0.010 & 0.084 / 0.044 & 0.182 / 0.046 & 0.238 / 0.040 \\
    Composite, soft target (4 seeds) & 0 / 0 & 0.0006 / 0.038 & 0.028 / 0.143 & 0.374 / 0.009 \\
    LSTM trained under noise, matched cut (8 seeds) & 0.0006 / 0.077 & 0.0017 / 0.081 & 0.021 / 0.127 & 0.016 / 0.204 \\
    LSTM trained clean, matched cut (8 seeds) & 0.0004 / 0.077 & 0.019 / 0.079 & 0.145 / 0.129 & 0.018 / 0.203 \\
    \bottomrule
  \end{tabular}}
\end{table*}

\section{Accuracy on the Aircraft Testbed}
\label{grdtlgn:app:cas-accuracy}

\begin{table}[t]
  \centering\footnotesize\setlength{\tabcolsep}{3.5pt}
  \caption{The lead specification~\eqref{grdtlgn:eq:cas-lead} on the held-out population, every circuit read after the AND chain. Committed and opposite (Opp.) are as in \cref{grdtlgn:tab:accuracy}. The constant label and the lookup emit a verdict and no code, so bound $0$ does not apply to them. The lookup maps the current tick's specification trits to the label.}
  \label{grdtlgn:tab:cas-accuracy}
  \begin{tabular}{lccccccc}
    \toprule
    Monitor & Acc. & Bal. acc. & Kappa & Recall V / U / S & Committed & Opp., $b=1$ & Opp., $b=0$ \\
    \midrule
    Constant $\SAT$ & 0.733 & 0.333 & 0 & 0.00 / 0.00 / 1.00 & 1 & 0.1407 & -- \\
    Exact monitor alone & 0.535 & 0.625 & 0.293 & 0.34 / 1.00 / 0.53 & 1 & 0 & 0 \\
    Lookup & 0.762 & 0.429 & 0.264 & 0.33 / 0.00 / 0.96 & 1 & 0.0878 & -- \\
    LSTM & 0.834 & 0.710 & 0.624 & 0.63 / 0.59 / 0.91 & 0.998 & 0.0001 & 0.0003 \\
    Gated, seed 28 & 0.575 & 0.597 & 0.309 & 0.30 / 0.88 / 0.61 & 0.890 & 0.0076 & 0.0076 \\
    Gated, seed 21 & 0.601 & 0.594 & 0.330 & 0.39 / 0.75 / 0.64 & 0.918 & 0.0162 & 0.0381 \\
    Ungated, seed 1 & 0.598 & 0.629 & 0.345 & 0.53 / 0.76 / 0.60 & 0.940 & 0.0045 & 0.0045 \\
    Ungated, seed 8 & 0.587 & 0.617 & 0.329 & 0.45 / 0.80 / 0.60 & 0.932 & 0.0102 & 0.0102 \\
    \bottomrule
  \end{tabular}
\end{table}

Of the $64$ sweeps, $63$ stopped on their own, and $38$ circuits decide both verdicts on the held-out population. \cref{grdtlgn:tab:cas-accuracy} gives the two best of each cell by held-out balanced accuracy among those, the four circuits the solver checks in \cref{grdtlgn:subsec:cas-bmc}. The circuits' balanced accuracy of $0.594$ to $0.629$ is close to the exact monitor's $0.625$. On the table policy's encounters gated seed 28 keeps its opposite-verdict share ($0.0073$). On the decided ticks the circuits reach accuracy $0.882$ to $0.936$, against the constant label's $0.859$. The twin specification adds a horizontal range of at least $2{,}000$ feet to the advisory-free case and shortens the final hold to $10$ seconds. On it the exact monitor reaches balanced accuracy $0.601$, and the best gated and ungated circuits $0.614$ and $0.630$. Hardened against the soft target, the circuit gives the opposite sign on fewer of the decided verdict-pair trits than its twin hardened against the code of the offline robustness from the same warm start. It does so on $123$ of $128$ seeds, by a median $0.063$. Its $\UNK$ recall is higher by a median $0.74$, because the code of the offline robustness never leaves both verdicts open.

\section{Reproducibility}
\label{grdtlgn:app:repro}

\noindent\textbf{Corpora and splits.} The parkour runs are those of the teacher policy's four training checkpoints (\cref{grdtlgn:app:checkpoints}). Training reads the training split of $10{,}011$ runs, step selection reads $192$ runs of the validation split evenly spaced by index, and the calibration set of distillation is $128$ runs of the training split evenly spaced by index, $750$ ticks each. The aircraft populations are those of \cref{grdtlgn:subsec:cas-setup}. Step selection there reads $192$ held-out encounters, and the calibration set is $128$ fit encounters of $60$ ticks, evenly spaced over the fit split. On both systems a third split is reserved and was read by no step. The twin aircraft specification of \cref{grdtlgn:app:cas-accuracy} is $H_{[0,25]}\big((N\wedge J)\vee\lozenge_{[0,15]}(C\,\mathbf{U}_{[0,25]}\,(Z\wedge\square_{[0,10]}W))\big)$, with $J$ a horizontal range of at least $2{,}000$ feet.

\noindent\textbf{Cells.} The parkour cell reads $86$ input trits and $32$ state trits through $20$ learned layers, $1{,}087$ learned gates in all. The layer widths are $178$, $135$, $102$, $78$, $59$, $45$ and $34$, then twelve layers of $32$. The last layer of $72$ holds the eight output gates and the $32$ selectors and $32$ write candidates of the multiplexer. The composite's learned part has the same widths and reads the monitor's eight trits as well. On the aircraft testbed both cells have $32$ state trits and $20$ learned layers, with $1{,}087$ learned gates in the gated cell and $1{,}055$ in the ungated one.

\noindent\textbf{Training.} Every GR-DTLGN stack on both systems, the composite's included, trains with Adam, gradients clipped at norm $1$ and a learning rate that decays on a cosine from $3\times 10^{-4}$ to $3\times 10^{-5}$ over $5{,}000$ steps at batch $32$. Backpropagation runs through windows of $32$ ticks. The commitment term enters at $\lambda_{\max}=0.5$ with exponent $2$ in its schedule, the numerical-monotonicity term at weight $0.3$, and the two-label loss at $W_d=3$ and $W_s=8$. Each seed keeps the step with the lowest validation error of its estimate of $\rho$. The parkour LSTM trains with Adam, gradients clipped at norm $1$ and a cosine decay from $3\times 10^{-3}$ to $3\times 10^{-4}$ over at most $20{,}000$ steps at batch $256$. It stops when every seed has gone three validations, one every $78$ steps, without improving its validation error, which happened at step $6{,}552$. The aircraft LSTM has $37{,}319$ parameters on its four margins and stopped at step $13{,}568$. The binary baseline trains for $5{,}000$ steps at batch $32$ with a learning rate from $3\times 10^{-3}$ to $3\times 10^{-4}$. It uses a softmax over the $16$ gates at temperature $1$ and an entropy term annealed as $0.5\,(t/T)^2$ in place of the commitment term.

\noindent\textbf{Distillation.} The warm start rounds every soft table at $\pm\tfrac13$. The first phase visits the layers from the output side to the input side, the gates of a layer in ascending order, and offers each gate the $172$ non-constant NM tables. It takes a replacement when the replacement lowers the count of \cref{grdtlgn:subsec:distillation}, and it stops after a sweep without a swap or at $20$ sweeps. The second phase offers the $17$ non-constant NM$\,\cap\,$IM tables at the recurrent positions whose table is NM but not IM, and it accepts the best one when it is at most $15$ above the current count. The four parkour seeds A0 to A3 stopped after $14$, $14$, $19$ and $15$ sweeps, and the aircraft sweeps after $2$ to $20$.

\noindent\textbf{Solver.} Every query runs in Z3, from the z3-solver package at version 4.16.0.0 as the project's lock file pins it. Each runs as one process on one CPU core with a limit of $1{,}500\,\mathrm{s}$, and the composite's checks with a limit of $3{,}600\,\mathrm{s}$. On the parkour corpus the base case runs $20$ ticks from the first tick. The step runs in eight forms, from a free circuit state at $k=0$, $1$, $2$, $4$ and $16$ and with the circuit also run over the input history at $k=1$, $2$ and $4$. A circuit counts as certified at every horizon when all eight forms are unsatisfiable. None of the $990$ bounded queries over the $99$ circuits we queried again under the nine relations reached the limit. On the aircraft testbed the base cases run $10$ and $15$ ticks, which took $319$ and $851\,\mathrm{s}$ for gated seed 28 at bound $1$. Its step at depth $0$ runs once for each count $m=0$ to $25$ of positions before tick $0$ at each bound from $1$ to $4$, in $0.8$ to $147.9\,\mathrm{s}$ per query. A watchdog stops any aircraft query that holds more than $24\,\mathrm{GB}$ of memory.

\noindent\textbf{Hardware and run times.} The GR-DTLGN stacks, their distillations, the composite and the LSTMs ran on one workstation with two NVIDIA RTX PRO 6000 Blackwell Max-Q Workstation Edition cards, and the binary baseline on a second machine with an NVIDIA RTX 5090. Every solver query ran on the CPU. On the parkour corpus the stack of A0 to A3 trained in $1{,}869\,\mathrm{s}$, the composite's four seeds in $1{,}891\,\mathrm{s}$, the eight LSTMs in $564\,\mathrm{s}$ and the binary baseline in $2{,}066\,\mathrm{s}$. One parkour distillation took $801$ to $1{,}066\,\mathrm{s}$. On the aircraft testbed the $32$-seed stacks trained in $289\,\mathrm{s}$ for the gated cell and $271\,\mathrm{s}$ for the ungated one, the eight LSTMs in $117\,\mathrm{s}$, and one distillation took $10.8$ to $88.8\,\mathrm{s}$.

\end{document}